\RequirePackage[svgnames,table]{xcolor}
\PassOptionsToPackage{inline,shortlabels}{enumitem}
\documentclass[11pt,letterpaper,twocolumn]{template/style}
\usepackage[numbers,sort&compress]{natbib}
\usepackage{subcaption}
\usepackage{placeins}
\usepackage[capitalize]{cleveref}
\usepackage{xspace}
\usepackage{adjustbox}
\usepackage{fontawesome5}

\DeclareMathOperator*{\argmax}{arg\,max}
\newtheoremstyle{epdplain}%
  {\topsep}{\topsep}{\itshape}{}%
  {\bfseries}{.}{5pt plus 1pt minus 1pt}%
  {\mbox{\thmname{#1}\thmnumber{ #2}\thmnote{ {\normalfont(#3)}}}}
\theoremstyle{epdplain}
\newtheorem{proposition}{Proposition}
\newtheorem{theorem}[proposition]{Theorem}
\crefname{proposition}{Prop.}{Props.}
\crefname{theorem}{Thm.}{Thms.}
\crefname{section}{Sec.}{Secs.}
\Crefname{section}{Section}{Sections}
\crefname{table}{Table}{Tables}
\crefname{figure}{Fig.}{Figs.}

\definecolor{dnred}{rgb}{0.78,0.12,0.12}
\newcommand{\dn}[1]{\textcolor{dnred}{#1}}
\newcommand{\etal}{et al.\xspace}
\setlist[itemize]{noitemsep,leftmargin=*,topsep=0em}
\setlist[enumerate]{noitemsep,leftmargin=*,topsep=0em}
\title{Teach What the Student Can Execute:\\Executable Privileged Distillation\\for Multi-Turn Whole-Slide Agents}
\runningtitle{Executable Privileged Distillation for Multi-Turn Whole-Slide Agents}
\author{Xinyu Yang\textsuperscript{1}, Qinghua Lin\textsuperscript{1}, Xin Liu\textsuperscript{1}\\
\textsuperscript{1}Fudan University, Shanghai, China\\
{\normalfont\fontsize{9.5}{11}\selectfont
\href{https://github.com/shipinboluo/EPD}{\textcolor{black}{\faGithub}\hspace{0.45em}Code}\hspace{1.1em}\textperiodcentered\hspace{1.1em}%
\href{https://huggingface.co/shipinboluo/EPD}{\raisebox{-0.5mm}{\includegraphics[height=2.8mm]{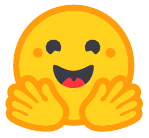}}\hspace{0.45em}Hugging Face}\hspace{1.1em}\textperiodcentered\hspace{1.1em}%
\href{https://www.modelscope.cn/models/shipinboluo/EPD}{\raisebox{-0.5mm}{\includegraphics[height=2.8mm]{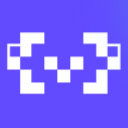}}\hspace{0.45em}ModelScope}}
}

\fancypagestyle{firststyle}{%
  \fancyhf{}
  \fancyhead[L]{\includegraphics[height=8mm]{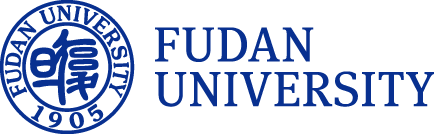}}
  \fancyfoot[R]{\footerfont\thepage}

}

\begin{document}
\raggedbottom
\begin{abstract}
\section*{Abstract}
Whole-slide diagnosis is a long-horizon, partially observable decision process: the reader decides where to look and at which magnification, what each field shows, and what to report.
On-policy distillation (OPD) from a \emph{privileged} teacher that sees lesion annotations gives dense per-turn supervision, but many of its targets cannot be executed by the student: the teacher points to lesions that the student cannot yet recognize, answers from views that the student never observes, and reports labels absent from the student's input.
We formalize this mismatch as the \emph{execution gap} and show that it offsets the first-order improvement of OPD.
\textbf{Executable Privileged Distillation (EPD)} replaces each teacher target, for navigation, field answers and the report, with the distribution inside a KL ball around the teacher that maximizes the advantage measured on the student's own continuations; a trajectory-level KL budget is split across turns in proportion to the squared advantage span.
On CAMELYON16, a Qwen3-VL-8B agent trained with EPD reaches 0.888 test AUROC against 0.809--0.852 for eight OPD and RL baselines trained in the same environment, and it retains reading at 40$\times$, with the highest recall of isolated tumor cells (0.525 vs.\ 0.198--0.447).
On 500 CAMELYON17 slides from five centers it reaches 0.899 AUROC (baselines 0.846--0.866).
Code: \url{https://github.com/shipinboluo/EPD}.
\end{abstract}

\maketitle
\section{Introduction}
\label{sec:intro}
\begin{figure}[t]
\centering
\includegraphics[width=\linewidth]{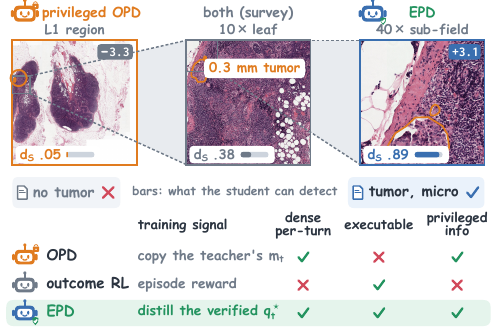}
\caption{\textbf{Learning from a privileged teacher.}
\emph{Top:} a 0.30\,mm micro-metastasis (CAMELYON16 test) at the power each student read it. Privileged OPD sees it only inside an L1 region and reports no tumor; EPD zooms to 40$\times$ and reports a micro-metastasis. Bars: the student's detection model $d_S$; a target the student cannot detect is not executable.
\emph{Bottom:} OPD distills the teacher's target $m_t$, outcome RL one reward per episode, and EPD $q^\star_t$, which moves toward the best executed candidates within a KL ball of $m_t$.}
\label{fig:teaser}
\end{figure}

A pathologist reads a whole-slide image (WSI) as a sequence of decisions: scan the tissue at low power, zoom into suspicious regions, confirm at high power, measure the largest focus, and report a diagnosis and a stage.
We train one vision-language model (VLM), Qwen3-VL-8B~\cite{bai2025qwen3vltechnicalreport} with LoRA~\cite{hu2021loralowrankadaptationlarge}, to make these decisions under a limited reading budget: where to look, what each field shows, and what to report.

Outcome rewards are sparse over 50--100 turns: our GRPO~\cite{shao2024deepseekmathpushinglimitsmathematical} baseline learns to stop immediately after the opening survey (16 reads per slide, 0.817 AUROC).
Because the training slides are annotated, a \emph{privileged} teacher that knows the lesion geometry, field labels and stage can instead give a dense target at every turn of the student's own trajectory, as in on-policy distillation (OPD)~\cite{agarwal2024onpolicydistillationlanguagemodels} with privileged context~\cite{opdv,vigos,qian2026medopdimprovingmedicalvisionlanguage,opsd,ttopd}; five such methods, reimplemented in our environment, reach 0.816--0.852 AUROC.

OPD assumes that what the teacher prefers is also best for the student.
Under partial observability, this assumption fails at all three decision layers: the teacher points at fields the student cannot see or cannot yet read, ignores the student's later moves and remaining budget, and answers from views and labels the student lacks (\cref{tab:layers}).
We call this loss the \emph{execution gap} $\Delta_{\text{exec}}(t)$; it is subtracted from the first-order improvement of OPD (\cref{prop:opd}), and no term of the OPD target accounts for it.
At 90 steps the teacher's top action is the student's best verified candidate in only 42\% of verified states, and the gap concentrates on a few turns (Gini of the advantage span 0.33).

Outcome rewards discard the direction that privilege provides, and a privileged planner's value used as the advantage causes the policy to stop early (AUROC 0.50--0.64; \cref{sec:supp_train}): privilege should set where the target starts, but which way and how far it moves must come from what the student executes.
\textbf{Executable Privileged Distillation (EPD)} sets each per-turn target to the distribution that maximizes the student's executed advantage inside a KL ball of radius $\varepsilon_t$ around the teacher, an exponential tilt of the teacher.
The advantages come from short student continuations launched from a cloned state, so the direction in which the target moves depends only on what the student observes and can execute.
A trajectory KL budget, split over verified turns in proportion to the squared advantage span $g_t^2$, bounds the trajectory KL to the teacher (\cref{prop:tr}) and maximizes an upper bound on the first-order gain (\cref{thm:alloc}).
The same operator sets the field-answer and report targets and reduces to OPD at zero radius, so each layer can be ablated independently.
Concurrent methods decide \emph{whether} to trust the teacher~\cite{xing2026trustregiononpolicydistillation,wang2026teachmagnitudedirectionverifieranchored,zhou2026sageopdselectiveagentguidedintervention}; EPD sets \emph{how far} the target moves.

On the 129 CAMELYON16 test slides, EPD reaches $0.888\pm0.020$ AUROC (three seeds) against 0.809--0.852 for eight baselines trained with the same code, initialization and training length, and its navigation and field-answer projections add 4.5 points; it also gives the best localization and staging and reaches 0.899 on 500 external CAMELYON17 slides.
It is the only arm that combines this AUROC with reading at 40$\times$, and it has the highest recall of isolated tumor cells and micro-metastases among all arms at every training length (\cref{tab:len}).

\noindent Our contributions are:
\begin{enumerate*}[label=(\arabic*)]
\item the execution gap of privileged distillation in partially observable multi-turn agents and its first-order cost to OPD;
\item the verified gap projection (VGP) with a trajectory KL budget, one operator for navigation, field answers and the report;
\item a factorial ablation of the three layers and a comparison with eight OPD and RL baselines, six zero-shot VLMs and three training-free agents on CAMELYON16 and CAMELYON17.
\end{enumerate*}

\section{Related Work}
\label{sec:related}

\paragraph{Pathology VLMs and slide agents.}
Pathology and medical VLMs are applied zero-shot or after instruction tuning and RL~\cite{medr1,medgemma,lingshu,pathor1}.
Training-free agents navigate gigapixel slides with zoom and pan tools~\cite{buckley2026navigatinggigapixelpathologyimages,chen2025pathagentinterpretableanalysiswholeslide,sun2025cpathagentagentbasedfoundationmodel,pathnavigate}, learn from recorded viewing behavior~\cite{wang2025pathologycotlearningvisualchainofthought}, or are benchmarked on evidence acquisition~\cite{liao2026evipathbenchbenchmarkingevidenceacquisition}.
Trained navigators are learned from outcome rewards or trajectory imitation for fast observation strategies~\cite{zhao2022rlogistfastobservationstrategy}, gym-style navigation~\cite{liu2024histogymreinforcementlearningenvironment}, active multi-magnification perception~\cite{chen2026agenticvisualreasoningwholeslide,xu2026mmnavagentmultimagnificationwsinavigation} and interactive tumor segmentation~\cite{mohamad2026interactiveslideimagesrlbased}.
Whole-slide MIL~\cite{abmil,transmil} on foundation-model features~\cite{midnight,conch} scores every tile of a slide; we study agents that read a limited number of fields and report what they read.

\paragraph{On-policy and privileged distillation.}
OPD trains the student on its own samples with a teacher target at every token~\cite{agarwal2024onpolicydistillationlanguagemodels}; DAgger~\cite{ross2011dagger} corrects the state distribution but keeps the expert's labels.
Privileged experts are distilled in driving~\cite{chen2019learningcheating}, adapted to the agent's partial observability~\cite{warrington2021a2d}, or mixed with RL per state when an imitation gap is detected~\cite{weihs2021advisor}.
For VLMs and medical VLMs, OPD and on-policy self-distillation use privileged or perception-decoupled teachers~\cite{opdv,li2026selfsupervisedvisualonpolicydistillation,ttopd,penaloza2026privilegedinformationdistillationlanguage,qian2026medopdimprovingmedicalvisionlanguage,vigos,yuan2026visionopdlearningfinedetails,opsd}.
All of them imitate the teacher's target as given; we reimplement OPD-V, ViGOS, Med-OPD, OPSD and reverse-KL OPD as baselines.

\begin{figure*}[t]
\centering
\includegraphics[width=\linewidth]{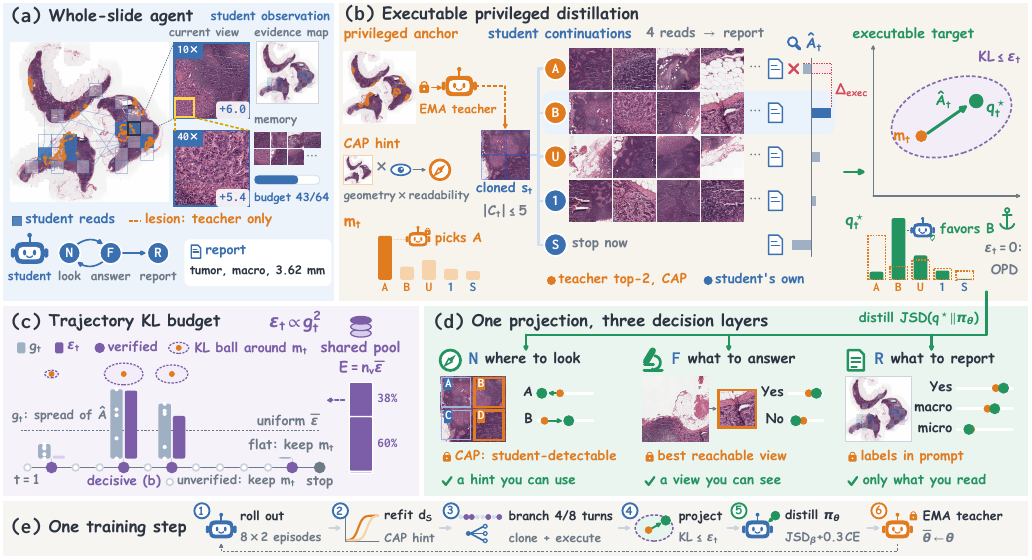}
\caption{\textbf{Overview of EPD.}
(a) A CAMELYON16 test episode (3.8\,mm macro-metastasis): the student sees its view, an evidence map and a memory; after a 16-field survey it alternates navigation (N) and field (F) turns and writes a report.
(b) On a verified N-turn each candidate is executed by the student from a cloned state ($h=4$ reads and a report); the advantages $\hat A_t$ tilt the teacher anchor $m_t$ to $q^\star_t$ inside a KL ball of radius $\varepsilon_t$. Red: the execution gap.
(c) The verified turns share the KL budget $E=n_v\bar\varepsilon$, split by $g_t^2$.
(d) The same projection sets the N, F and R targets; at radius zero EPD is privileged OPD.
(e) One training step. Numbers in (b)--(d) are illustrative.}
\label{fig:overview}
\end{figure*}

\paragraph{Reliability of OPD targets.}
Concurrent works handle teachers that are unreliable on the student's states by masking, verifier-anchored advantages, selective intervention and related corrections~\cite{liao2026multiturnonpolicydistillationprefix,liu2026privilegedguidancemisalignsstatematched,su2026selfdistillationselfpracticeprivilegedinformation,wang2026teachmagnitudedirectionverifieranchored,xing2026trustregiononpolicydistillation,zhang2026absoluteimitationanchoredresidual,zhou2026pivotpivotawarepolicyself,zhou2026sageopdselectiveagentguidedintervention}.
EPD never discards the teacher: it moves the target inside a KL ball around the teacher, in a direction set by multi-step student continuations and by an amount set by a trajectory budget, and recovers OPD at radius zero.

\paragraph{Trust regions and KL-regularized RL.}
CPI~\cite{kakade2002cpi}, TRPO~\cite{trpo} and PPO~\cite{schulman2017proximalpolicyoptimizationalgorithms} bound the policy change per update, and REPS~\cite{peters2010reps}, MPO~\cite{abdolmaleki2018mpo} and AWR~\cite{peng2019advantageweightedregressionsimplescalable} give the closed form $q\propto m\,e^{A/\beta}$; EPD instead constrains the deviation of the target from a privileged teacher (\cref{tab:objectives}).

\section{Multi-Turn Slide Agent}
\label{sec:setup}

\paragraph{Environment.}
Each slide is a five-level pyramid (\cref{fig:overview}a): an L0 tissue overview, L1 regions (nested up to 12 times), L2 scan blocks of 2$\times$2 leaves ($\approx$5$\times$), L3 leaves ($\approx$10$\times$) and L4 sub-fields, 4$\times$4 per leaf ($\approx$40$\times$; \cref{tab:supp_levels}).
The agent has 31 actions: enter one of 16 children, pan in four directions, jump to one of eight suspicious marks, go up, return to the overview, and stop (\cref{sec:supp_agent}).
The reading budget is $B=64$ \emph{new} fields; revisits and moves without a new read are free, stopping requires at least four reads, and turns are capped at $4B$.
The observation $o_t$ at turn $t$ is the overview with an evidence map of read fields and suspicious marks (read L2/L3 fields with positive score not yet confirmed at higher power), the current view with letter boxes on legal children, and a text memory (path, recent findings, measured diameter, remaining budget, and, for each option, its unread tissue and probe prior $\hat y_v$, defined below).

\paragraph{Turns and report.}
One Qwen3-VL-8B~\cite{bai2025qwen3vltechnicalreport} with a LoRA~\cite{hu2021loralowrankadaptationlarge} adapter (rank 64) handles three turn types.
An \emph{N-turn} emits one action token from a masked 31-way distribution.
An \emph{F-turn} follows every new read and answers whether the field contains metastatic breast cancer; its score $\phi=\log p(\text{Yes})-\log p(\text{No})$ is written into the evidence map.
The \emph{R-turn} sees the evidence map, read statistics, the top findings, the measured diameter and a probe prior, and gives the diagnosis $D\in\{\text{Yes},\text{No}\}$ and, in a separate forward pass, the stage $G\in\{\text{N},\text{I},\text{M},\text{L}\}$ (negative, isolated tumor cells (ITC), micro-, macro-metastasis; indexed 0--3).
The slide score is $r_D=\log p(\text{Yes})-\log p(\text{No})$.
A measurement tool reports the diameter of the largest 4-adjacent cluster of leaves with $\phi>0$ or a positive sub-field, and the report lists the highest-scoring L3/L4 fields as evidence.

\paragraph{Opening survey and probe prior.}
Before the episode, the frozen field reader of stage S0 (below) is run once on every tissue leaf at low power (94 leaves per test slide on average), and a linear probe fitted on training labels maps its hidden state to a probe prior $\hat y_v$, the predicted probability that leaf $v$ holds tumor; this pass lies outside the budget $B$, which counts the fields read at L2--L4.
Every episode (training rollouts, verification branches and evaluation) starts with a forced survey of the 16 L3 leaves with the highest $\hat y_v$; the policy then spends the remaining 48 reads.
The R-turn prompt also summarizes a second probe $\hat y^{\text{leaf}}_v$ (tumor probability from the leaf view) over the read leaves; every trained arm and zero-shot policy uses the same survey and priors.

\paragraph{Training and data.}
\emph{S0} fine-tunes the field reader on labeled tiles and merges it into the base model; \emph{S1} is behavior cloning (BC) of a scripted reading protocol that uses $\hat y_v$ and $\hat y^{\text{leaf}}_v$ but no slide label; \emph{S2} is on-policy distillation from the shared S1 adapter for 90 steps; each step rolls out 8 training slides (4 positive) twice at temperature 1, builds the targets of \cref{sec:method} and performs two AdamW updates (Algorithm~1, \cref{sec:supp_train}).
At test time, decoding is greedy and the agent sees only $o_{\le t}$: no teacher, planner, branch or label is used.
The teacher is an exponential moving average (EMA, rate $\omega=0.05$) of the student with a privileged prompt that contains the lesion geometry (the lesion fraction $\lambda$ of every node), the slide label $y$, the field labels $y_v$, the stage $y_G$ and the largest diameter, none of which enters the student's input.
All labels come from the lesion annotations (\cref{sec:supp_agent}); $\lambda$ is the annotated tumor-area fraction of a node.
We use CAMELYON16 (C16)~\cite{bejnordi2017camelyon16} (200 training, 48 development and 129 test slides, 49 positive) and, as the external set, CAMELYON17 (C17)~\cite{bandi2019camelyon17} (500 slides, five centers, patient-level pN).
The training length is the same for every arm and is fixed on the development set (\cref{sec:length}).

\section{Executable Privileged Distillation}
\label{sec:method}

EPD modifies only the construction of the S2 targets.

\subsection{Execution gap}
\label{sec:gap}
The student's information state is $s_t=o_{\le t}$; the privileged information $z$ of \cref{sec:setup} is a hidden state of the environment, and the teacher is $m_t=m(\cdot\mid o_{\le t},z)$.
The return $R$ of an episode scores its report, $J(\pi)=\mathbb{E}_\pi R$, and $d^\pi_t$ is the state distribution at turn $t$.
Let $Q^\pi(s_t,a)$ be the expected return of the \emph{student} when it executes $a$, continues with its own policy and writes its report, $V^\pi(s_t)=\mathbb{E}_{\pi}Q^\pi(s_t,\cdot)$ and $A^\pi=Q^\pi-V^\pi$.
The execution gap of turn $t$ is
\begin{equation}
\Delta_{\text{exec}}(t)=\max_a Q^\pi(s_t,a)-\mathbb{E}_{a\sim m_t}Q^\pi(s_t,a)\ \ge 0 ,
\label{eq:gap}
\end{equation}
the loss incurred by following the teacher rather than the best action the student can execute.
The same definition applies to the F- and R-turns, whose actions are the answer tokens.
The gap has four sources (\cref{tab:layers}): the teacher's target depends on unobserved $z$ (G1, unreachable), points to a field whose lesion the student cannot detect (G2, unusable), ignores the student's later moves and remaining budget (G3, planning-blind), and the loss weights all turns alike although few turns decide the slide (G4, operator-blind).

\begin{proposition}[Imitation pays $\Delta_{\text{exec}}$]
\label{prop:opd}
Let $\pi^x_\alpha=(1-\alpha)\pi+\alpha x$ be a conservative distillation step toward targets $x$, with horizon $H$ and return span $\bar R$. Then
\begin{equation}
\begin{aligned}
J(\pi^m_\alpha)-J(\pi)
&=\alpha\sum_t\mathbb{E}_{s\sim d^\pi_t}\bigl[(\max_aQ^\pi_t-V^\pi_t)\\
&\qquad-\Delta_{\text{exec}}(t)\bigr]+\rho_m,
\end{aligned}
\label{eq:pdl}
\end{equation}
with $|\rho_m|\le\alpha^2H^2\bar R$.
\end{proposition}
The proposition follows from the performance-difference lemma~\cite{kakade2002cpi}; wherever $\Delta_{\text{exec}}(t)>\max_aQ^\pi-V^\pi$, imitating the teacher has a negative first-order effect.

\subsection{Verified gap projection}
\label{sec:tvgp}
\paragraph{Verified turns, candidates and returns.}
From each trajectory we distill $n_n=8$ N-turns (the last one and seven sampled at random); on $n_v=4$ of them (the three with the largest teacher--student Jensen--Shannon divergence (JSD) and the last) the target is verified.
The candidate set is $C_t=\text{top-2}(m_t)\cup\{a_t,\arg\max\pi_\theta,\arg\max p_{\text{CAP}}\}$, with $a_t$ the executed action, $p_{\text{CAP}}$ the planner of \cref{sec:cap}, the S1 script's action replacing the CAP action on negative slides, and $|C_t|\le5$.
For each $c\in C_t$ we clone the environment, execute $c$, let the current student continue greedily for $h=4$ new reads (at most $4h$ turns) and write its report, and record $r_c=\log p(D{=}y)+\tfrac12\log p(G{=}y_G)$ (no $G$ term on negative slides; weight $\tfrac12$ as in the GRPO reward).
Branches use the current weights and receive no gradient; $r_c$ is a greedy $h$-read estimate of $Q^\pi(s_t,c)$.

\paragraph{Advantage and projection.}
With the baseline $b_t=(1-\mu)\,m_t|_{C_t}+\mu\,\mathrm{Unif}(C_t)$, $m_t|_{C_t}$ the teacher renormalized on $C_t$ and $\mu=0.2$ ensuring that every candidate contributes, the advantage is $\hat A_t(c)=r_c-\sum_{c'}b_t(c')r_{c'}$ on $C_t$ and $0$ elsewhere, and its span is $g_t=\max_c\hat A_t(c)-\min_c\hat A_t(c)$.
The target is the KL-constrained \emph{verified gap projection} (VGP)
\begin{equation}
\begin{aligned}
q_t^\star&=\argmax_q\ \mathbb{E}_{a\sim q}[\hat A_t(a)]\ \ \text{s.t.}\ \ \mathrm{KL}(q\,\|\,m_t)\le\varepsilon_t,\\
q_t^\star(a)&\propto m_t(a)\,e^{\hat A_t(a)/\beta_t},
\end{aligned}
\label{eq:vgp}
\end{equation}
the exponential tilt of KL-regularized RL~\cite{peters2010reps,abdolmaleki2018mpo,peng2019advantageweightedregressionsimplescalable}; $\beta_t$ is found by bisection so that the constraint is tight.
Turns with $\varepsilon_t=0$ or $g_t<\delta=0.02$ keep $q^\star_t=m_t$.

The target is no worse than the teacher under $\hat A_t$, stays within $\mathrm{TV}(q^\star_t,m_t)\le\sqrt{\varepsilon_t/2}$, preserves the teacher's preferences among unverified actions, and reduces to the OPD target at $\varepsilon_t=0$ (P1--P3 in the appendix).

\subsection{Trajectory KL budget}
\label{sec:budget}
\begin{figure*}[t]
\centering
\includegraphics[width=\linewidth]{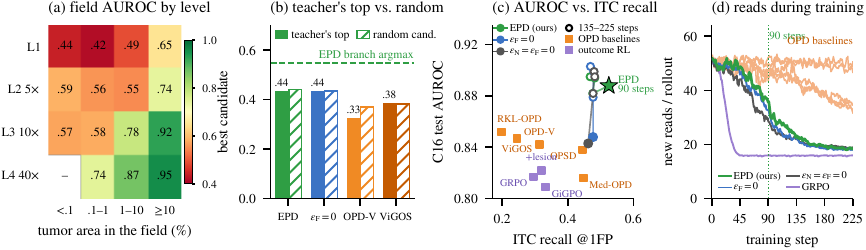}
\caption{\textbf{Detectability, teacher gap and training length.}
(a) AUROC of the student's field answers by pyramid level and tumor area, median over the 12 trained arms (C16 test).
(b) Fraction of development states where the teacher's top action, or a random candidate, is the best candidate under full continuations (OPD-V, ViGOS: seed 61, each with its own hint); dashed: EPD's branch argmax.
(c) C16 test AUROC against ITC recall at one false-positive field: our arms at 90 (filled) and 135--225 steps (hollow), 90-step baselines (squares).
(d) New reads per training rollout (smoothed, seeds 7/53/61); dotted: the training length.}
\label{fig:mech}
\end{figure*}
Each trajectory receives the KL budget $E=n_v\bar\varepsilon$ ($\bar\varepsilon=0.3$), split over its verified turns as
\begin{equation}
\varepsilon_t=\min\Bigl(\varepsilon_{\max},\ E\,\frac{g_t^2}{\sum_{t'}g_{t'}^2}\Bigr),\qquad \varepsilon_{\max}=1 .
\label{eq:alloc}
\end{equation}
The results below assume $\hat A=A^\pi$ (proofs in the appendix).

\begin{theorem}[Trajectory improvement over OPD]
\label{thm:traj}
For any $\varepsilon_t\ge0$,
$J(\pi^{q^\star}_\alpha)-J(\pi^m_\alpha)\ge\alpha\sum_t\mathbb{E}[\Gamma_t]-2\alpha^2H^2\bar R$, where $\Gamma_t=\mathbb{E}_{q^\star_t}A^\pi-\mathbb{E}_{m_t}A^\pi$ satisfies $0\le \Gamma_t\le\min\{\Delta_{\text{exec}}(t),\,g_t\sqrt{\varepsilon_t/2}\}$, and is non-decreasing in $\varepsilon_t$.
\end{theorem}
EPD thus recovers part of what \cref{prop:opd} subtracts from OPD: at most $g_t\sqrt{\varepsilon_t/2}$ per turn, bounded by the best of the $|C_t|\le5$ verified candidates.

By the KL chain rule, the target trajectory stays within KL $E$ of the teacher's, so $\bar\varepsilon$ bounds its deviation (\cref{prop:tr}); a fixed per-turn radius is the uniform split.

\begin{proposition}[Allocation]
\label{thm:alloc}
Under $\sum_t\varepsilon_t\le E$:
(a) $\varepsilon_t\propto g_t^2$ maximizes the upper bound $\sum_tg_t\sqrt{\varepsilon_t/2}$ (Cauchy--Schwarz); relative to a uniform split it gains the factor $1/\zeta$, $\zeta=\|g\|_1/(\sqrt{n_v}\|g\|_2)\in[1/\sqrt{n_v},1]$, which is larger when $g$ is concentrated;
(b) for small radii the optimum is $\varepsilon_t\propto\sigma_t^2$, $\sigma_t^2=\mathrm{Var}_{m_t}(A^\pi)$, and $g_t^2$ is its Popoviciu upper bound, free of the teacher's possibly miscalibrated probabilities.
\end{proposition}
With an estimation error $e_t$ in $\hat A_t$ the gain is guaranteed positive only if $\hat g_t>\mathrm{span}(e_t)$ (\cref{prop:err}), hence turns with $g_t<\delta$ retain the teacher target ($e_t$ is measured in \cref{sec:mech}).

\subsection{One operator on three decision layers}
\label{sec:views}
\Cref{tab:layers} applies \cref{eq:vgp} with a layer-specific anchor, candidate set, return and radius.

\begin{table}[t]
\caption{\textbf{One operator on three decision layers} and the gap sources of \cref{sec:gap} each addresses (N-turn: CAP hint G2, branches G3, radius G4). At radius 0 with the evidence view, every layer is privileged OPD.}
\label{tab:layers}
\centering\small
\setlength{\tabcolsep}{2pt}
\resizebox{\linewidth}{!}{\begin{adjustbox}{max width=\linewidth}
\begin{tabular}{@{}llllll@{}}
\toprule
Layer & Gap & Anchor $m$ & Candidates & Return & Radius \\
\midrule
N-turn (where to look) & G2, G3, G4 & EMA + CAP hint & top-2$(m)\cup\{a_t,\arg\max\pi,\arg\max\text{CAP}\}$ & student branch & $\propto g_t^2$, $E=4\times0.3$ \\
F-view (what the teacher sees) & G1 & -- & reachable teacher views & $\log p_{\text{EMA}}(y_v)$ & $\infty$ \\
F-answer (field Yes/No) & G1, G2 & EMA on chosen view & $\{$Yes, No$\}$ & $\mathbb{1}[a{=}y_v]$ & 0.3 \\
R-diagnosis & G1 & EMA + label text & $\{$Yes, No$\}$ & $\mathbb{1}[a{=}y]$ & 0.3 \\
R-stage & G1 & EMA + label text & $\{$N, I, M, L$\}$ & $-|a-y_G|/3$ & 0.3 \\
\bottomrule
\end{tabular}
\end{adjustbox}}
\end{table}

\paragraph{Field and report turns.}
The OPD teacher of an F-turn also sees the privileged evidence child, which the student often cannot read, and answers ``Yes'' on evidence absent from the student's pixels; EPD instead shows it the \emph{reachable} view on which it reads the field label best (G1).
Even on that view, the teacher may be confident about a lesion that the student cannot read, or uncertain on a hard negative, so EPD also projects its answer toward the field label (G2).
Distilling the R-turn teacher, whose prompt holds the label, stage and diameter, teaches the student to answer ``Yes, macro'' regardless of what it has read~\cite{su2026selfdistillationselfpracticeprivilegedinformation}; the report projection keeps the target close to the teacher and short of the label (settings: \cref{tab:layers,sec:supp_train}).

\subsection{Capability-aware hint}
\label{sec:cap}
The OPD hint names the child with the largest unread lesion, which is of no use when the focus is undetectable at low power or unreachable within the remaining budget.
The capability-aware planner (CAP) scores each legal action by the probability that the \emph{student} detects a lesion within $h$ reads,
\begin{equation}
\begin{aligned}
U(a)&=1-\prod_{k=1}^{h}\bigl(1-d_S(\ell_k,\lambda_k)\bigr),\\
p_{\text{CAP}}(a)&\propto e^{U(a)/\tau_c},
\end{aligned}
\label{eq:cap}
\end{equation}
where $(\ell_k,\lambda_k)$ are the level and lesion fraction of the $k$-th unread field reached after $a$ by descending into the child with the largest lesion fraction, $U(\texttt{S})=\tfrac12\mathbb{1}[\text{an L4 positive exists}]$ (stopping is worth half a detection) and $\tau_c=0.1$.
The detection model $d_S$ is a per-level logistic regression on $\log_{10}\lambda$, refit each step from the student's recent F-turns on positive training slides around a monotone prior (appendix).
The top-2 CAP actions enter the teacher prompt as a hint (on negative slides: check the most suspicious tissue), and the CAP argmax is also a candidate in $C_t$: CAP only proposes candidates, and the direction of the target is determined by execution.

\subsection{Objective and cost}
\label{sec:obj}
\begin{table*}[t]
\caption{\textbf{Main results} on CAMELYON16 test and CAMELYON17, $B=64$. Trained arms: AUROC mean{\scriptsize$\pm$}s.d.\ over seeds 7/53/61, other columns three-seed means. ITC / micro / macro: lesion recall at one false-positive field per slide. Metrics: \cref{sec:exp}.}
\label{tab:main}
\centering\footnotesize
\setlength{\tabcolsep}{1.37pt}
\begin{adjustbox}{max width=\linewidth}
\begin{tabular}{@{}lcccccccccccccccc@{}}
\toprule
& \multicolumn{6}{c}{CAMELYON16 slide diagnosis} & \multicolumn{4}{c}{C16 localization} & & & \multicolumn{4}{c}{CAMELYON17 (5 centers)} \\
\cmidrule(lr){2-7}\cmidrule(lr){8-11}\cmidrule(l){14-17}
Method & AUROC & AUPRC & AUROC$_{\text{mi}}$ & Se@95Sp & Sp@95Se & ECE$\downarrow$ & hit@1 & ITC & micro & macro & $\kappa_{\text{meas}}$ & reads/L4 & AUROC & AUPRC & worst & evid. \\
\midrule
\multicolumn{17}{@{}l}{\emph{Zero-shot VLM}} \\
Qwen3-VL-8B & .605 & .455 & .538 & .041 & .138 & .620 & .449 & .065 & .061 & .459 & .000 & 57.1/37.3 & .487 & .314 & .284 & .540 \\
Qwen3-VL-32B & .698 & .653 & .611 & .286 & .150 & .589 & .531 & .215 & .251 & .676 & .033 & 18.3/2.2 & .773 & .633 & .642 & .520 \\
MedGemma-27B & .690 & .666 & .612 & .510 & .075 & .206 & .653 & .435 & .414 & \textbf{.892} & .629 & 23.4/3.6 & .789 & .752 & .650 & .400 \\
MedGemma-1.5-4B & .742 & .753 & .592 & .490 & .175 & .262 & .592 & .416 & .388 & .838 & .269 & 27.9/3.8 & .780 & .744 & .674 & .460 \\
Lingshu-32B & .620 & .523 & .531 & .163 & .175 & .195 & .531 & .160 & .175 & .676 & .138 & 21.3/1.6 & .696 & .558 & .544 & .480 \\
Patho-R1-7B & .629 & .513 & .601 & .122 & .087 & .580 & .612 & .164 & .297 & .865 & .002 & 25.9/7.3 & .681 & .474 & .577 & .480 \\
\multicolumn{17}{@{}l}{\emph{Training-free agent}} \\
PathAgent & .513 & .415 & .525 & .041 & .025 & .626 & .102 & .012 & .011 & .135 & .072 & 13.6/2.1 & .525 & .324 & .465 & .080 \\
PathNavigate & .516 & .417 & .418 & .061 & .013 & .628 & .367 & .056 & .137 & .486 & .052 & 25.0/15.0 & .560 & .372 & .444 & .360 \\
BEACON & .551 & .416 & .517 & .000 & .062 & .586 & .041 & .001 & .011 & .027 & .078 & 5.0/0.0 & .484 & .310 & .320 & .000 \\
\multicolumn{17}{@{}l}{\emph{Trained in our environment}} \\
S1 BC (init.) & .647 & .612 & .500 & .347 & .125 & .179 & .510 & .184 & .221 & .784 & .179 & 60.4/19.9 & .789 & .668 & .709 & .440 \\
GRPO & .817{\scriptsize$\pm$.003} & .759 & .718 & .408 & .208 & .209 & .667 & .295 & .297 & .730 & .533 & 16.0/0 & .850 & .788 & .742 & .453 \\
GRPO + lesion & .822{\scriptsize$\pm$.003} & .765 & .725 & .374 & .229 & .178 & .687 & .319 & .323 & .766 & .609 & 16.0/0 & .854 & .790 & .747 & .467 \\
GiGPO & .809{\scriptsize$\pm$.028} & .761 & .703 & .374 & .254 & .174 & .687 & .332 & .333 & .766 & .592 & 16.0/0 & .846 & .792 & .743 & .460 \\
OPD-V & .842{\scriptsize$\pm$.010} & .798 & .752 & .408 & .217 & .473 & .660 & .314 & .338 & .721 & .340 & 60.5/30.6 & .866 & .819 & .764 & .453 \\
ViGOS & .847{\scriptsize$\pm$.011} & .811 & .763 & .442 & .383 & .134 & .605 & .245 & .237 & .712 & .607 & 60.4/24.2 & .859 & .809 & .748 & .447 \\
OPSD & .838{\scriptsize$\pm$.008} & .801 & .747 & .422 & .254 & .240 & .776 & .445 & .511 & .883 & .555 & 59.8/31.1 & .857 & .811 & .756 & .527 \\
Med-OPD & .816{\scriptsize$\pm$.027} & .794 & .698 & .415 & .117 & .274 & .755 & .447 & .520 & .865 & .463 & 60.6/31.0 & .861 & .819 & .759 & .547 \\
RKL-OPD & .852{\scriptsize$\pm$.007} & .809 & .772 & .463 & .300 & .379 & .537 & .198 & .215 & .712 & .327 & 60.1/29.8 & .856 & .802 & .754 & .420 \\
\midrule
EPD, $\varepsilon_{\text{N}}{=}\varepsilon_{\text{F}}{=}0$ & .843{\scriptsize$\pm$.009} & .803 & .758 & .483 & .300 & .157 & .748 & .462 & .466 & .856 & .621 & 46.1/7.9 & .892 & .849 & .792 & .600 \\
EPD, $\varepsilon_{\text{F}}{=}0$ & .848{\scriptsize$\pm$.003} & .824 & .757 & .503 & .212 & .172 & .748 & .477 & .493 & .874 & .640 & 48.2/8.8 & .897 & .860 & .788 & .633 \\
\textbf{EPD (ours)} & \textbf{.888}{\scriptsize$\pm$.020} & \textbf{.858} & \textbf{.819} & \textbf{.578} & \textbf{.438} & \textbf{.117} & \textbf{.803} & \textbf{.525} & \textbf{.545} & \textbf{.892} & \textbf{.668} & 51.9/11.7 & \textbf{.899}{\scriptsize$\pm$.011} & \textbf{.868} & \textbf{.825} & \textbf{.653} \\
\bottomrule
\end{tabular}
\end{adjustbox}
\end{table*}
\predisplaypenalty=0 
The loss is the per-turn first-token JSD (mixture weight 0.5) to the projected targets plus a label term,
\begin{equation}
\begin{aligned}
\mathcal{L}={}&\sum_{t\in\mathcal{N}}\mathrm{JSD}\bigl(q_t^\star\,\|\,\pi_\theta\bigr)+\sum_{f\in\mathcal{F}}\mathrm{JSD}\bigl(q^F_f\,\|\,\pi_\theta\bigr)\\
&+\mathrm{JSD}\bigl(q^R\,\|\,\pi_\theta\bigr)+0.3\,\mathrm{CE}_{\text{label}}(F,D,G),
\end{aligned}
\label{eq:loss}
\end{equation}
\predisplaypenalty=10000
where $\mathcal{N}$ and $\mathcal{F}$ are the distilled N- and F-turns, $q^F_f$ and $q^R$ the projected F- and R-targets, and the first token is the action, the Yes/No answer or the stage.
The answer cross-entropy to the labels $y_v$, $y$, $y_G$ (ACE) keeps the answer heads that provide the returns accurate (F accuracy 0.92; 0.10 without ACE); all EPD variants use it; the OPD baselines keep their published losses.
At test time, EPD reads fewer fields and runs faster (32 vs.\ 39--40\,s/slide for OPD, \cref{tab:supp_cost}).

\section{Experiments}
\label{sec:exp}
\begin{figure*}[t]
\centering
\includegraphics[width=\linewidth]{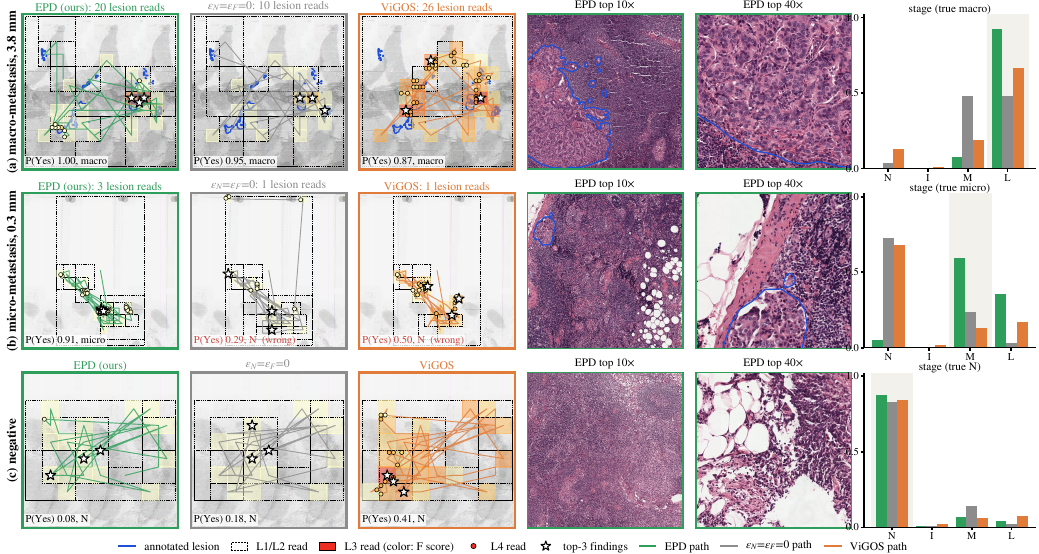}
\caption{\textbf{Case studies} on CAMELYON16 test slides (90 steps, seed 7): (a) a 3.8\,mm macro-metastasis, (b) a 0.3\,mm micro-metastasis, (c) a negative slide.
Reads of EPD (green), EPD with $\varepsilon_{\text{N}}{=}\varepsilon_{\text{F}}{=}0$ (gray) and ViGOS (orange): boxes are reads (L3 colored by F-score, dots: 40$\times$ sub-fields), lines are paths, stars the top-3 findings, blue contours the annotation (unseen by the agents).
Right: EPD's top 10$\times$ and 40$\times$ fields and the stage distributions of the three reports (shaded: true stage).}
\label{fig:cases}
\end{figure*}

\paragraph{Protocol.}
The primary endpoint is the slide AUROC of $r_D$ on the 129 CAMELYON16 test slides, which are never used for model selection (mean $\pm$ s.d.\ over three seeds); significance uses a paired bootstrap over slides (\cref{tab:supp_boot}), and a \emph{three-seed ensemble} ranks and averages the seeds' $r_D$.
Secondary endpoints use the annotations of \cref{sec:setup} (details in \cref{sec:supp_results}): AUROC$_{\text{mi}}$, the AUROC of negative against micro-metastatic slides; hit@1, whether the top evidence field of a positive slide lies on a lesion; lesion recall at one false-positive field per slide by lesion size (ITC ${<}0.2$, micro 0.2--2, macro ${\ge}2$\,mm); and $\kappa_{\text{meas}}$, the quadratic-weighted $\kappa$ of the stage from the measured diameter.
On C17 the AUROC omits ITC-only slides, worst is the lowest per-center AUROC, and evid.\ the hit@1 on the 50 annotated slides.

\paragraph{Baselines.}
All trained arms share code, environment, S1 adapter, survey, probe prior and the 90-step schedule, and differ only in their targets (\cref{sec:supp_base}).
\emph{Variants of EPD} set the radius of the N-turn ($\varepsilon_{\text{N}}$), F-answer ($\varepsilon_{\text{F}}$) or report ($\varepsilon_{\text{R}}$) layer of \cref{tab:layers} to zero and keep every other component; $\varepsilon_{\text{N}}{=}\varepsilon_{\text{F}}{=}0$ is the privileged-OPD control with our CAP hint, F-view, report projection and ACE.
\emph{Outcome RL} uses no teacher: GRPO as in Med-R1~\cite{medr1,shao2024deepseekmathpushinglimitsmathematical}, GRPO + lesion, adding a lesion-visit reward as in AdaptivePath~\cite{chen2026agenticvisualreasoningwholeslide}, and GiGPO~\cite{gigpo} with step-level advantages; retuned over 11 configurations, the best reaches 0.855, still below EPD (\cref{tab:supp_grpo,fig:supp_tune}).
\emph{OPD} imitates a privileged teacher; the methods differ in hint, view, divergence and token weighting: OPD-V~\cite{opdv}, ViGOS~\cite{vigos}, OPSD~\cite{opsd}, Med-OPD~\cite{qian2026medopdimprovingmedicalvisionlanguage} and reverse-KL OPD~\cite{ttopd} (RKL-OPD), each in its published configuration ($\varepsilon=0$, no ACE, no report projection, evidence F-view; adding ACE lowers their AUROC, \cref{tab:supp_ace}).
\emph{Zero-shot VLMs}: Qwen3-VL-8B/32B~\cite{bai2025qwen3vltechnicalreport}, MedGemma-27B/1.5-4B~\cite{medgemma}, Lingshu-32B~\cite{lingshu} and Patho-R1-7B~\cite{pathor1}; \emph{training-free agents}: PathAgent~\cite{chen2025pathagentinterpretableanalysiswholeslide}, PathNavigate~\cite{pathnavigate} and BEACON~\cite{beacon} with open models.

\subsection{Main results}
\label{sec:main}
EPD reaches 0.888 AUROC (\cref{tab:main}), whereas the eight baselines trained in the same environment reach 0.809--0.852.
EPD outperforms every baseline at every seed (\cref{tab:supp_seed3}), 19 of the 24 per-seed paired bootstraps have $p<0.05$, and its three-seed ensemble (0.902) outperforms that of every baseline, by $+0.037$ over the strongest, RKL-OPD ($p=0.047$).
From the shared S1 initialization (0.647), EPD gains 24.1 points and the trained baselines 16.2--20.5; zero-shot VLMs and training-free agents reach 0.51--0.74, and MIL at the same 64 tiles 0.74--0.80 (whole-slide MIL and PathCTM~\cite{pathctm}; \cref{tab:supp_mil}).
GRPO and GiGPO stop after the survey, whereas the OPD baselines spend almost the whole budget.
EPD is best on every CAMELYON16 diagnosis, localization and staging column (\cref{tab:supp_extra}); at the report's own decision threshold, OPD-V classifies every negative slide as positive, while EPD has the highest accuracy (0.811; \cref{fig:supp_gap}).
On CAMELYON17 our three arms reach 0.892--0.899 AUROC (baselines 0.846--0.866) and 0.560--0.631 patient-level pN $\kappa$ (at most 0.458; \cref{tab:supp_c17}).

\begin{table}[t]
\caption{\textbf{Ablations} (C16 test, 90 steps, three-seed means, one change per row). w/o: radius 0; A$\to$B: A replaced by B; $\Delta$: AUROC points against EPD.}
\label{tab:abl}
\centering\small
\setlength{\tabcolsep}{2.5pt}
\resizebox{\linewidth}{!}{\begin{tabular}{@{}lcccccc@{}}
\toprule
Change & AUROC & $\Delta$ & $\kappa_{\text{meas}}$ & AUROC$_{\text{mi}}$ & Sp@95Se & reads / L4 \\
\midrule
EPD (full) & .888 & -- & .668 & .819 & .438 & 51.9 / 11.7 \\
w/o N-turn proj.\ ($\varepsilon_{\text{N}}{=}0$) & .859 & $-$2.9 & .589 & .790 & .325 & 44.3 / 6.7 \\
w/o F-answer proj.\ ($\varepsilon_{\text{F}}{=}0$) & .848 & $-$4.0 & .640 & .757 & .212 & 48.2 / 8.8 \\
w/o both ($\varepsilon_{\text{N}}{=}\varepsilon_{\text{F}}{=}0$) & .843 & $-$4.5 & .621 & .758 & .300 & 46.1 / 7.9 \\
w/o report proj.\ ($\varepsilon_{\text{R}}{=}0$) & .877 & $-$1.1 & .606 & .805 & .346 & 48.6 / 9.1 \\
$\varepsilon_t$: $\propto g_t^2\to$ uniform & .863 & $-$2.5 & .636 & .782 & .325 & 50.4 / 9.8 \\
$\bar\varepsilon$: $0.3\to0.1$ & .863 & $-$2.5 & .696 & .776 & .279 & 48.9 / 9.3 \\
F-view: reachable $\to$ evidence & .862 & $-$2.6 & .670 & .780 & .263 & 48.8 / 7.4 \\
hint: CAP $\to$ largest lesion & .866 & $-$2.2 & .760 & .772 & .258 & 59.1 / 26.1 \\
w/o ACE & .849 & $-$3.9 & .686 & .753 & .171 & 46.9 / 7.7 \\
\bottomrule
\end{tabular}}
\end{table}

\subsection{Ablations}
\label{sec:abl}
\paragraph{Three layers.}
In \cref{tab:abl}, the N-turn layer alone moves AUROC from 0.843 to 0.848, the F-answer layer alone to 0.859, and both together to 0.888 ($+4.5$, more than the sum 2.1; ensemble 0.851 to 0.902, $p=0.001$), consistent with better-calibrated field answers making the N-turn branch returns more informative.
\Cref{tab:nav} separates navigation from field scoring by counting only where each arm reads: after the survey EPD reads a lesion on 0.667 of the positive slides, against 0.347--0.476 for its three ablations ($p<0.001$, paired bootstrap), and it hits the largest fraction of isolated tumor cells and micro-metastases with less than half the post-survey reads of the OPD baselines (18.6 vs.\ 39.6--42.1).

\begin{table}[t]
\caption{\textbf{Navigation without scores} (49 positive C16 test slides, 90 steps, three-seed means; full version in \cref{tab:supp_nav}). Reads after the 16-field survey; prec.: fraction of post-survey 40$\times$ reads on a lesion; slides: fraction of slides with a post-survey lesion hit; ITC / micro / macro: fraction of lesions hit after the survey.}
\label{tab:nav}
\centering\small
\setlength{\tabcolsep}{3pt}
\resizebox{\linewidth}{!}{\begin{tabular}{@{}lcccccc@{}}
\toprule
Method & reads & prec. & slides & ITC & micro & macro \\
\midrule
EPD & 18.6 & \textbf{.231} & .667 & \textbf{.152} & \textbf{.251} & \textbf{.568} \\
EPD, $\varepsilon_{\text{F}}{=}0$ & 13.9 & .136 & .476 & .086 & .118 & .351 \\
EPD, $\varepsilon_{\text{N}}{=}0$ & 7.6 & .221 & .415 & .086 & .119 & .198 \\
EPD, $\varepsilon_{\text{N}}{=}\varepsilon_{\text{F}}{=}0$ & 9.1 & .166 & .347 & .071 & .091 & .189 \\
\midrule
ViGOS & 39.8 & .161 & .571 & .128 & .166 & .405 \\
OPD-V & 40.5 & .148 & .415 & .064 & .084 & .315 \\
OPSD & 40.5 & \textbf{.231} & .626 & .141 & .180 & \textbf{.568} \\
Med-OPD & 42.1 & .204 & \textbf{.673} & .140 & .191 & .423 \\
RKL-OPD & 39.6 & .150 & .408 & .059 & .070 & .315 \\
\bottomrule
\end{tabular}}
\end{table}

\paragraph{Other parts.}
Every other row lowers AUROC, AUROC$_{\text{mi}}$ and Sp@95Se: a uniform split or a smaller KL budget ($\bar\varepsilon=0.1$) by 2.5 points, the evidence F-view by 2.6, removing ACE by 3.9, and removing the report projection by 1.1, which also lowers $\kappa_{\text{meas}}$ from 0.668 to 0.606.
The largest-lesion hint spends the budget on large lesions that the student can already confirm (59.1 vs.\ 51.9 reads, 26.1 vs.\ 11.7 at 40$\times$), raising $\kappa_{\text{meas}}$ to 0.760 at a cost of 2.2 AUROC points.

\subsection{Mechanism}
\label{sec:mech}
\paragraph{The teacher's first choice is often not the best executable action.}
In EPD's training logs, the teacher's top action is the best verified candidate on only 0.41--0.44 of verified states at 90 steps (\cref{fig:supp_mech}a); the Gini coefficient of $g_t$ within a trajectory is 0.32--0.34, and 45\% of verified turns keep the teacher ($g_t<\delta$).
One cause is detectability: at L1/L2 field answers are at chance below 10\% tumor (AUROC 0.42--0.59) and reliable only at L3/L4 with ${\ge}1\%$ tumor (0.78--0.95; \cref{fig:mech}a).
With their own hints, the teachers of OPD-V and ViGOS pick the best candidate no more often than a random one (0.326 vs.\ 0.371, 0.385 vs.\ 0.383; \cref{fig:mech}b).

\paragraph{The branch estimate tracks full continuations.}
To measure the error $e_t$ of \cref{prop:err}, we replace the $h=4$ branches by full greedy continuations to the report on 1066 development states: the spans correlate (Spearman 0.593) and the two argmaxes agree on 0.548 of states (teacher 0.435, random 0.441; \cref{fig:supp_mech}b).
On these states, $g^2$ allocation gains $+0.033$ to first order, $4\times$ that of a uniform or shuffled split ($+0.008$, $+0.009$), as much as the $\sigma^2$ optimum of \cref{thm:alloc} (\cref{fig:supp_mech}c).

\paragraph{Case studies.}
In \cref{fig:cases}, EPD finds the macro-metastasis (a) in 43 reads, alone reports the micro-metastasis (b), and stops after 28 reads on the negative slide (c; \cref{sec:supp_cases}).

\subsection{Training length and seeds}
\label{sec:length}
\begin{table}[t]
\caption{\textbf{Longer training costs small lesions} (C16 test, three-seed means). 40$\times$: sub-fields read per slide; ITC / micro: lesion recall at one false-positive field per slide. Full version: \cref{tab:supp_len,tab:supp_lenloc}.}
\label{tab:len}
\centering\small
\setlength{\tabcolsep}{2.5pt}
\resizebox{\linewidth}{!}{\begin{tabular}{@{}l cccc c cccc@{}}
\toprule
& \multicolumn{4}{c}{90 steps (used)} && \multicolumn{4}{c}{225 steps} \\
\cmidrule(lr){2-5}\cmidrule(l){7-10}
Method & AUROC & 40$\times$ & ITC & micro && AUROC & 40$\times$ & ITC & micro \\
\midrule
GRPO & .817 & 0 & .295 & .297 && .821 & 0 & .250 & .252 \\
GRPO + lesion & .822 & 0 & .319 & .323 && .820 & 0 & .279 & .294 \\
OPD-V & .842 & 30.6 & .314 & .338 && .774 & 22.1 & .300 & .324 \\
ViGOS & .847 & 24.2 & .245 & .237 && .860 & 27.6 & .272 & .298 \\
OPSD & .838 & 31.1 & .445 & .511 && .871 & 38.4 & .386 & .406 \\
Med-OPD & .816 & 31.0 & .447 & .520 && .845 & 27.2 & .457 & .523 \\
RKL-OPD & .852 & 29.8 & .198 & .215 && .610 & 18.4 & .117 & .134 \\
\midrule
EPD (ours) & .888 & 11.7 & .525 & .545 && .895 & 0.0 & .468 & .478 \\
\bottomrule
\end{tabular}}
\end{table}

\paragraph{Length rule and small lesions.}
All arms are trained for the longest S2 length on a 45-step grid at which every navigating arm still reads at least one 40$\times$ sub-field per development slide on average, since small lesions are hard to see below 40$\times$ (\cref{fig:mech}a).
Our arms stop reading at 40$\times$ between 90 and 135 steps (\cref{fig:supp_l4}a), when their reads per rollout also fall (\cref{fig:mech}d), so the rule selects 90 steps.
Longer training raises the AUROC of some arms but reduces small-lesion recall (\cref{tab:len}): from 90 to 225 steps, ITC and micro recall fall for six of the eight arms and 40$\times$ reading for four.
From 135 steps on, our arms (\cref{tab:supp_lenloc}) reach 0.88--0.90 AUROC but read at most 0.4 sub-fields per slide at 40$\times$, visit isolated tumor cells no more often than the survey alone, and recall fewer small lesions.
EPD at 90 steps is the only point that combines AUROC near 0.89 with 40$\times$ reading, and its ITC and micro-metastasis recall are the highest among all arms at every length ($p\le0.043$ for micro-metastases against every longer training of our arms; \cref{fig:mech}c).

\paragraph{More seeds.}
Over six seeds at 90 steps (7, 29, 41, 53, 61, 83), EPD reaches 0.878$\pm$0.017, against 0.853$\pm$0.007 for $\varepsilon_{\text{F}}{=}0$ and 0.847$\pm$0.011 for $\varepsilon_{\text{N}}{=}\varepsilon_{\text{F}}{=}0$; it outperforms the latter on all six seeds, and its worst seed (0.864) exceeds that arm's mean.

\section{Limitations and Conclusion}
\label{sec:conclusion}

\paragraph{Limitations.}
\label{sec:limits}
The opening survey and the probe prior are trained with slide labels and cost one low-power reader pass per tissue leaf; every arm uses them.
All arms share one training length, set by a reading rule on the development slides.
Training EPD costs $1.73\times$ as much as training EPD with $\varepsilon_{\text{N}}{=}\varepsilon_{\text{F}}{=}0$ and requires a clonable environment.
We evaluate a single organ and task, without pathologist review.

\paragraph{Conclusion.}
In a partially observable multi-turn agent, EPD anchors each target at the privileged teacher and moves it inside a KL ball along the student's own executed advantages, with radii from a trajectory KL budget; at radius zero it reduces to OPD.
Among all trained arms, it gives the best diagnosis and localization on both datasets and the best staging on CAMELYON16, and it alone attains this AUROC while reading at 40$\times$, with the highest ITC recall.

{\small
  \bibliographystyle{ieeenat_fullname}
  \bibliography{main}

@String(PAMI = {IEEE Trans. Pattern Anal. Mach. Intell.})

@String(ECCV= {Eur. Conf. Comput. Vis.})

@String(NIPS= {Adv. Neural Inform. Process. Syst.})

@String(ICLR = {Int. Conf. Learn. Represent.})

@String(AAAI = {AAAI})

@String(PAMI  = {IEEE TPAMI})

@String(ECCV  = {ECCV})

@String(NIPS  = {NeurIPS})

@String(ICLR  = {ICLR})

@misc{buckley2026navigatinggigapixelpathologyimages,
  title={Navigating Gigapixel Pathology Images with Large Multimodal Models},
  author={Thomas A. Buckley and Kian R. Weihrauch and Katherine Latham and Andrew Z. Zhou and Padmini A. Manrai and Arjun K. Manrai},
  year={2025}, eprint={2511.19652}, archivePrefix={arXiv}, primaryClass={cs.CV}}

@inproceedings{chen2025pathagentinterpretableanalysiswholeslide,
  title={{PathAgent}: Toward Interpretable Analysis of Whole-Slide Pathology Images via Large Language Model-Based Agentic Reasoning},
  author={Jingyun Chen and Linghan Cai and Zhikang Wang and Yi Huang and Songhan Jiang and Shenjin Huang and Hongpeng Wang and Yongbing Zhang},
  booktitle={European Conference on Computer Vision (ECCV)}, series={Lecture Notes in Computer Science},
  pages={482--499}, year={2026}, publisher={Springer}, doi={10.1007/978-3-032-37422-6_28}}

@inproceedings{sun2025cpathagentagentbasedfoundationmodel,
  title={{CPathAgent}: An Agent-based Foundation Model for Interpretable High-Resolution Pathology Image Analysis Mimicking Pathologists' Diagnostic Logic},
  author={Yuxuan Sun and Yixuan Si and Chenglu Zhu and Kai Zhang and Zhongyi Shui and Bowen Ding and Tao Lin and Lin Yang},
  booktitle={Advances in Neural Information Processing Systems}, volume={38}, pages={112743--112801}, year={2025}, doi={10.52202/085713-3404}}

@article{wang2025pathologycotlearningvisualchainofthought,
  title={{Pathology-CoT}: Learning Visual Chain-of-Thought Agents from Expert Whole-Slide Image Diagnosis Behaviour},
  author={Sheng Wang and Ruiming Wu and Charles Herndon and Songhao Li and Yihang Liu and Shunsuke Koga and Xiaowei Xu and David E. Elder and Jonathan Alex Miles and Annie Jin and Ikuko Hirai and Meaghan Dougher and Jeanne Shen and Zhi Huang},
  journal={Nature Biomedical Engineering}, year={2026}, doi={10.1038/s41551-026-01739-y}}

@misc{liao2026evipathbenchbenchmarkingevidenceacquisition,
      title={{EviPathBench}: Benchmarking Evidence Acquisition and Reasoning in Vision-Language Models for Whole-Slide Pathology}, 
      author={Dankai Liao and Tianyi Zhang and Yufeng Wu and Xinyue Zhang and Qiaochu Xue and Zeyu Liu and Dachun Zhao and Linghan Cai and Yueming Jin},
      year={2026},
      eprint={2607.19261},
      archivePrefix={arXiv},
      primaryClass={cs.CV},
      url={https://arxiv.org/abs/2607.19261}, 
}

@misc{liu2024histogymreinforcementlearningenvironment,
      title={{HistoGym}: A Reinforcement Learning Environment for Histopathological Image Analysis}, 
      author={Zhi-Bo Liu and Xiaobo Pang and Jizhao Wang and Shuai Liu and Chen Li},
      year={2024},
      eprint={2408.08847},
      archivePrefix={arXiv},
      primaryClass={eess.IV},
      url={https://arxiv.org/abs/2408.08847}, 
}

@misc{chen2026agenticvisualreasoningwholeslide,
      title={Agentic Visual Reasoning in Whole-Slide Pathology Images via Active Perception}, 
      author={Jingyun Chen and Fengchun Liu and Linghan Cai and Songhan Jiang and Shenjin Huang and Hongpeng Wang and Lequan Yu and Yongbing Zhang},
      year={2026},
      eprint={2608.08648},
      archivePrefix={arXiv},
      primaryClass={cs.CV},
      url={https://arxiv.org/abs/2608.08648}, 
}

@misc{xu2026mmnavagentmultimagnificationwsinavigation,
      title={{MMNavAgent}: Multi-Magnification {WSI} Navigation Agent for Clinically Consistent Whole-Slide Analysis}, 
      author={Zhengyang Xu and Han Li and Jingsong Liu and Linrui Xie and Xun Ma and Xin You and Shihui Zu and Ayako Ito and Xinyu Hao and Hongming Xu and Shaohua Kevin Zhou and Nassir Navab and Peter J. Schüffler},
      year={2026},
      eprint={2603.02079},
      archivePrefix={arXiv},
      primaryClass={cs.CV},
      url={https://arxiv.org/abs/2603.02079}, 
}

@misc{mohamad2026interactiveslideimagesrlbased,
      title={Interactive Whole Slide Images for {RL}-based Tumour Segmentation}, 
      author={Mohamad Mohamad and Francesco Ponzio and Maxime Gassier and Nicolas Pote and Xavier Descombes},
      year={2026},
      eprint={2608.16607},
      archivePrefix={arXiv},
      primaryClass={cs.CV},
      url={https://arxiv.org/abs/2608.16607}, 
}

@inproceedings{zhao2022rlogistfastobservationstrategy,
  title={{RLogist}: Fast Observation Strategy on Whole-Slide Images with Deep Reinforcement Learning},
  author={Boxuan Zhao and Jun Zhang and Deheng Ye and Jian Cao and Xiao Han and Qiang Fu and Wei Yang},
  booktitle={Proceedings of the AAAI Conference on Artificial Intelligence}, volume={37}, number={3}, pages={3570--3578}, year={2023}, doi={10.1609/aaai.v37i3.25467}}

@misc{yuan2026visionopdlearningfinedetails,
      title={{Vision-OPD}: Learning to See Fine Details for Multimodal {LLMs} via On-Policy Self-Distillation}, 
      author={Qianhao Yuan and Jie Lou and Xing Yu and Hongyu Lin and Le Sun and Xianpei Han and Yaojie Lu},
      year={2026},
      eprint={2605.18740},
      archivePrefix={arXiv},
      primaryClass={cs.CV},
      url={https://arxiv.org/abs/2605.18740}, 
}

@misc{qian2026medopdimprovingmedicalvisionlanguage,
      title={{Med-OPD}: Improving Medical Vision-Language Models via Evidence-Aware On-Policy Distillation}, 
      author={Yunhang Qian and Jiaquan Yu and Jiawei Liu and Meng Wang and Hongwei Bran Li and Xiaobin Hu},
      year={2026},
      eprint={2607.16303},
      archivePrefix={arXiv},
      primaryClass={cs.CV},
      url={https://arxiv.org/abs/2607.16303}, 
}

@misc{zhang2026absoluteimitationanchoredresidual,
      title={Beyond Absolute Imitation: Anchored Residual Guidance for Privileged On-Policy Distillation}, 
      author={Wenhao Zhang},
      year={2026},
      eprint={2606.10385},
      archivePrefix={arXiv},
      primaryClass={cs.LG},
      url={https://arxiv.org/abs/2606.10385}, 
}

@misc{li2026selfsupervisedvisualonpolicydistillation,
      title={Self-Supervised Visual On-Policy Distillation}, 
      author={Yijiang Li and Yijun Liang and Yunjie Tian and Bingyang Wang and Ke Zhang and Zhenfei Yin and Di Fu and Philip Torr and Nuno Vasconcelos},
      year={2026},
      eprint={2608.14144},
      archivePrefix={arXiv},
      primaryClass={cs.CV},
      url={https://arxiv.org/abs/2608.14144}, 
}

@misc{zhou2026pivotpivotawarepolicyself,
      title={{PIVOT}: Pivot-Aware On Policy Self Distillation for Multi-Turn {VLM} Agents}, 
      author={Jiazhou Zhou and Hu Zhou and Yucheng Chen and Jinyuan Qu and Ying-Cong Chen and Lei Zhang},
      year={2026},
      eprint={2609.35303},
      archivePrefix={arXiv},
      primaryClass={cs.CV},
      url={https://arxiv.org/abs/2609.35303}, 
}

@misc{xing2026trustregiononpolicydistillation,
      title={Trust Region On-Policy Distillation}, 
      author={Xingrun Xing and Haoqing Wang and Boyan Gao and Ziheng Li and Yehui Tang},
      year={2026},
      eprint={2606.01249},
      archivePrefix={arXiv},
      primaryClass={cs.LG},
      url={https://arxiv.org/abs/2606.01249}, 
}

@misc{wang2026teachmagnitudedirectionverifieranchored,
      title={Teach the Magnitude, Not the Direction: Verifier-Anchored Credit Assignment for Multi-Turn Multi-Step {LLM} Agents}, 
      author={Zechuan Wang and Siyuan Lu and Hongxuan Zhang and Linjian Mo and Chenyi Zhuang and Leilei Gan},
      year={2026},
      eprint={2608.13179},
      archivePrefix={arXiv},
      primaryClass={cs.AI},
      url={https://arxiv.org/abs/2608.13179}, 
}

@misc{su2026selfdistillationselfpracticeprivilegedinformation,
      title={From Self-Distillation to Self-Practice: Privileged Information for Multi-Turn Agents}, 
      author={Xingyu Su and Abhishek Kumar and Qing Ping and Youzhi Luo and Jonathan Buck and Zach Zhang and Subramanian Chidambaram and Vinayak Arannil},
      year={2026},
      eprint={2609.29051},
      archivePrefix={arXiv},
      primaryClass={cs.AI},
      url={https://arxiv.org/abs/2609.29051}, 
}

@misc{liao2026multiturnonpolicydistillationprefix,
      title={Multi-Turn On-Policy Distillation with Prefix Replay}, 
      author={Baohao Liao and Hanze Dong and Christof Monz and Xinxing Xu and Li Dong and Furu Wei},
      year={2026},
      eprint={2607.04763},
      archivePrefix={arXiv},
      primaryClass={cs.LG},
      url={https://arxiv.org/abs/2607.04763}, 
}

@misc{liu2026privilegedguidancemisalignsstatematched,
      title={When Privileged Guidance Misaligns: State-Matched Routing and Contextualized Self-Distillation for Multi-Turn Agents}, 
      author={Junzhuo Liu and Weiwei Li and Jun Ling and Peng Wang},
      year={2026},
      eprint={2608.05219},
      archivePrefix={arXiv},
      primaryClass={cs.AI},
      url={https://arxiv.org/abs/2608.05219}, 
}

@misc{zhou2026sageopdselectiveagentguidedintervention,
      title={{SAGE-OPD}: Selective Agent-Guided Intervention for Multi-Turn On-Policy Distillation}, 
      author={Yuhang Zhou and Lizhu Zhang and Yifan Wu and Mingyi Wang and Bo Peng and Jiayi Liu and Xiangjun Fan and Zhuokai Zhao},
      year={2026},
      eprint={2606.19659},
      archivePrefix={arXiv},
      primaryClass={cs.CL},
      url={https://arxiv.org/abs/2606.19659}, 
}

@misc{penaloza2026privilegedinformationdistillationlanguage,
      title={Privileged Information Distillation for Language Models}, 
      author={Emiliano Penaloza and Dheeraj Vattikonda and Nicolas Gontier and Alexandre Lacoste and Laurent Charlin and Massimo Caccia},
      year={2026},
      eprint={2602.04942},
      archivePrefix={arXiv},
      primaryClass={cs.LG},
      url={https://arxiv.org/abs/2602.04942}, 
}

@misc{peng2019advantageweightedregressionsimplescalable,
      title={Advantage-Weighted Regression: Simple and Scalable Off-Policy Reinforcement Learning}, 
      author={Xue Bin Peng and Aviral Kumar and Grace Zhang and Sergey Levine},
      year={2019},
      eprint={1910.00177},
      archivePrefix={arXiv},
      primaryClass={cs.LG},
      url={https://arxiv.org/abs/1910.00177}, 
}

@inproceedings{agarwal2024onpolicydistillationlanguagemodels,
  title={On-Policy Distillation of Language Models: Learning from Self-Generated Mistakes},
  author={Rishabh Agarwal and Nino Vieillard and Yongchao Zhou and Piotr Stanczyk and Sabela Ramos and Matthieu Geist and Olivier Bachem},
  booktitle={International Conference on Learning Representations (ICLR)}, year={2024}}

@misc{shao2024deepseekmathpushinglimitsmathematical,
      title={{DeepSeekMath}: Pushing the Limits of Mathematical Reasoning in Open Language Models}, 
      author={Zhihong Shao and Peiyi Wang and Qihao Zhu and Runxin Xu and Junxiao Song and Xiao Bi and Haowei Zhang and Mingchuan Zhang and Y. K. Li and Y. Wu and Daya Guo},
      year={2024},
      eprint={2402.03300},
      archivePrefix={arXiv},
      primaryClass={cs.CL},
      url={https://arxiv.org/abs/2402.03300}, 
}

@inproceedings{hu2021loralowrankadaptationlarge,
  title={{LoRA}: Low-Rank Adaptation of Large Language Models},
  author={Edward J. Hu and Yelong Shen and Phillip Wallis and Zeyuan Allen-Zhu and Yuanzhi Li and Shean Wang and Lu Wang and Weizhu Chen},
  booktitle={International Conference on Learning Representations (ICLR)}, year={2022}}

@misc{bai2025qwen3vltechnicalreport,
      title={{Qwen3-VL} Technical Report}, 
      author={Shuai Bai and Yuxuan Cai and Ruizhe Chen and Keqin Chen and Xionghui Chen and Zesen Cheng and Lianghao Deng and Wei Ding and Chang Gao and Chunjiang Ge and Wenbin Ge and Zhifang Guo and Qidong Huang and Jie Huang and Fei Huang and Binyuan Hui and Shutong Jiang and Zhaohai Li and Mingsheng Li and Mei Li and Kaixin Li and Zicheng Lin and Junyang Lin and Xuejing Liu and Jiawei Liu and Chenglong Liu and Yang Liu and Dayiheng Liu and Shixuan Liu and Dunjie Lu and Ruilin Luo and Chenxu Lv and Rui Men and Lingchen Meng and Xuancheng Ren and Xingzhang Ren and Sibo Song and Yuchong Sun and Jun Tang and Jianhong Tu and Jianqiang Wan and Peng Wang and Pengfei Wang and Qiuyue Wang and Yuxuan Wang and Tianbao Xie and Yiheng Xu and Haiyang Xu and Jin Xu and Zhibo Yang and Mingkun Yang and Jianxin Yang and An Yang and Bowen Yu and Fei Zhang and Hang Zhang and Xi Zhang and Bo Zheng and Humen Zhong and Jingren Zhou and Fan Zhou and Jing Zhou and Yuanzhi Zhu and Ke Zhu},
      year={2025},
      eprint={2511.21631},
      archivePrefix={arXiv},
      primaryClass={cs.CV},
      url={https://arxiv.org/abs/2511.21631}, 
}

@inproceedings{chen2019learningcheating,
  title={Learning by Cheating},
  author={Dian Chen and Brady Zhou and Vladlen Koltun and Philipp Kr{\"a}henb{\"u}hl},
  booktitle={Proceedings of the Conference on Robot Learning (CoRL)}, series={PMLR}, volume={100}, pages={66--75}, year={2020}}

@inproceedings{ross2011dagger,
  title={A Reduction of Imitation Learning and Structured Prediction to No-Regret Online Learning},
  author={Ross, St{\'e}phane and Gordon, Geoffrey J. and Bagnell, J. Andrew},
  booktitle={Proceedings of the Fourteenth International Conference on Artificial Intelligence and Statistics (AISTATS)},
  series={PMLR}, volume={15}, pages={627--635}, year={2011}}

@inproceedings{warrington2021a2d,
  title={Robust Asymmetric Learning in {POMDPs}},
  author={Warrington, Andrew and Lavington, Jonathan W. and Scibior, Adam and Schmidt, Mark and Wood, Frank},
  booktitle={Proceedings of the 38th International Conference on Machine Learning (ICML)}, series={PMLR}, volume={139}, pages={11013--11023}, year={2021}}

@inproceedings{weihs2021advisor,
  title={Bridging the Imitation Gap by Adaptive Insubordination},
  author={Weihs, Luca and Jain, Unnat and Liu, Iou-Jen and Salvador, Jordi and Lazebnik, Svetlana and Kembhavi, Aniruddha and Schwing, Alexander},
  booktitle=NIPS, volume={34}, pages={19134--19146}, year={2021}}

@inproceedings{peters2010reps,
  title={Relative Entropy Policy Search},
  author={Peters, Jan and M{\"u}lling, Katharina and Altun, Yasemin},
  booktitle={Proceedings of the AAAI Conference on Artificial Intelligence}, volume={24}, number={1}, pages={1607--1612}, year={2010}, doi={10.1609/aaai.v24i1.7727}}

@inproceedings{abdolmaleki2018mpo,
  title={Maximum a Posteriori Policy Optimisation},
  author={Abdolmaleki, Abbas and Springenberg, Jost Tobias and Tassa, Yuval and Munos, Remi and Heess, Nicolas and Riedmiller, Martin},
  booktitle={ICLR}, year={2018}}

@article{bejnordi2017camelyon16,
  title={Diagnostic Assessment of Deep Learning Algorithms for Detection of Lymph Node Metastases in Women With Breast Cancer},
  author={Ehteshami Bejnordi, Babak and Veta, Mitko and van Diest, Paul Johannes and van Ginneken, Bram and Karssemeijer, Nico and Litjens, Geert and van der Laak, Jeroen A. W. M. and {the CAMELYON16 Consortium}},
  journal={JAMA}, volume={318}, number={22}, pages={2199--2210}, year={2017}, doi={10.1001/jama.2017.14585}}

@article{bandi2019camelyon17,
  title={From Detection of Individual Metastases to Classification of Lymph Node Status at the Patient Level: The {CAMELYON17} Challenge},
  author={B{\'a}ndi, P{\'e}ter and Geessink, Oscar and Manson, Quirine and Van Dijk, Marcory and Balkenhol, Maschenka and Hermsen, Meyke and Ehteshami Bejnordi, Babak and Lee, Byungjae and Paeng, Kyunghyun and Zhong, Aoxiao and Li, Quanzheng and Ghazvinian Zanjani, Farhad and Zinger, Svitlana and Fukuta, Keisuke and Komura, Daisuke and Ovtcharov, Vlado and Cheng, Shenghua and Zeng, Shaoqun and Thagaard, Jeppe and Dahl, Anders B. and Lin, Huangjing and Chen, Hao and Jacobsson, Ludwig and Hedlund, Martin and Cetin, Melih and Halici, Eren and Jackson, Hunter and Chen, Richard and Both, Fabian and Franke, Jorg and Kusters-Vandevelde, Heidi and Vreuls, Willem and Bult, Peter and van Ginneken, Bram and van der Laak, Jeroen and Litjens, Geert},
  journal={IEEE Trans. Med. Imag.}, volume={38}, number={2}, pages={550--560}, year={2019}, doi={10.1109/TMI.2018.2867350}}

@misc{opdv,
  title={{OPD-V}: Visual On-Policy Self-Distillation with Modality Balance},
  author={Aniri and Jinhe Bi and Peng Liao and Zengjie Jin and Volker Tresp and Fei Shen and Yunpu Ma and Tat-Seng Chua},
  year={2026}, eprint={2608.05131}, archivePrefix={arXiv}, primaryClass={cs.CV}}

@inproceedings{gigpo,
  title={Group-in-Group Policy Optimization for {LLM} Agent Training},
  author={Lang Feng and Zhenghai Xue and Tingcong Liu and Bo An},
  booktitle={Advances in Neural Information Processing Systems}, volume={38}, pages={51797--51830}, year={2025}, doi={10.52202/085713-1544}}

@inproceedings{pathctm,
  title={Thinking in Scales: Accelerating Gigapixel Pathology Image Analysis via Adaptive Continuous Reasoning},
  author={Jiusong Ge and Yingkang Zhan and Wenjie Zhao and Di Zhang and Ke Wang and Jiashuai Liu and Chunze Yang and Chengzu Li and Jian Zhang and Yuxin Dong and Ni Zhang and Qidong Liu and Mireia Crispin-Ortuzar and Huazhu Fu and Chen Li and Zeyu Gao},
  booktitle={Proceedings of the 43rd International Conference on Machine Learning (ICML)}, series={PMLR}, volume={306}, pages={34407--34417}, year={2026}}

@inproceedings{abmil,
  title={Attention-based Deep Multiple Instance Learning},
  author={Maximilian Ilse and Jakub M. Tomczak and Max Welling},
  booktitle={Proceedings of the 35th International Conference on Machine Learning (ICML)}, series={PMLR}, volume={80}, pages={2127--2136}, year={2018}}

@inproceedings{kakade2002cpi,
  title={Approximately Optimal Approximate Reinforcement Learning},
  author={Sham Kakade and John Langford},
  booktitle={Proceedings of the Nineteenth International Conference on Machine Learning (ICML)}, pages={267--274}, year={2002}}

@inproceedings{midnight,
  title={Training State-of-the-Art Pathology Foundation Models with Orders of Magnitude Less Data},
  author={Mikhail Karasikov and Joost van Doorn and Nicolas K{\"a}nzig and Melis Erdal Cesur and Hugo Mark Horlings and Robert Berke and Fei Tang and Sebastian Ot{\'a}lora},
  booktitle={Medical Image Computing and Computer Assisted Intervention (MICCAI)}, series={Lecture Notes in Computer Science},
  pages={573--583}, year={2025}, publisher={Springer}, doi={10.1007/978-3-032-04984-1_55}}

@article{medr1,
  title={{Med-R1}: Reinforcement Learning for Generalizable Medical Reasoning in Vision-Language Models},
  author={Yuxiang Lai and Jike Zhong and Ming Li and Shitian Zhao and Yuheng Li and Konstantinos Psounis and Xiaofeng Yang},
  journal={IEEE Trans. Med. Imag.}, volume={45}, number={6}, pages={2727--2737}, year={2026}, doi={10.1109/TMI.2026.3661001}}

@article{conch,
  title={A Visual-Language Foundation Model for Computational Pathology},
  author={Ming Y. Lu and Bowen Chen and Drew F. K. Williamson and Richard J. Chen and Ivy Liang and Tong Ding and Guillaume Jaume and Igor Odintsov and Long Phi Le and Georg Gerber and Anil V. Parwani and Andrew Zhang and Faisal Mahmood},
  journal={Nature Medicine}, volume={30}, number={3}, pages={863--874}, year={2024}, doi={10.1038/s41591-024-02856-4}}

@misc{ttopd,
  title={Unbiased Top-$k$ Estimation for On-Policy Distillation},
  author={Linjian Meng and Siyuan Gan and YuHan Li and Xiran Wang and Ziyang Ding and Ditang Gou and Yiming Wu and Zhen Zhao},
  year={2026}, eprint={2609.34447}, archivePrefix={arXiv}, primaryClass={cs.CL}}

@inproceedings{trpo,
  title={Trust Region Policy Optimization},
  author={John Schulman and Sergey Levine and Philipp Moritz and Michael I. Jordan and Pieter Abbeel},
  booktitle={Proceedings of the 32nd International Conference on Machine Learning (ICML)}, series={PMLR}, volume={37}, pages={1889--1897}, year={2015}}

@misc{schulman2017proximalpolicyoptimizationalgorithms,
  title={Proximal Policy Optimization Algorithms},
  author={John Schulman and Filip Wolski and Prafulla Dhariwal and Alec Radford and Oleg Klimov},
  year={2017}, eprint={1707.06347}, archivePrefix={arXiv}, primaryClass={cs.LG}}

@article{medgemma,
  title={An Open Vision-Language Model for Diverse Medical Applications},
  author={Andrew Sellergren and Sahar Kazemzadeh and Fereshteh Mahvar and Atilla Kiraly and Madeleine Traverse and Timo Kohlberger and Chufan Gao and Ronnachai Jaroensri and Shawn Xu and Fayaz Jamil and others},
  journal={Nature Medicine}, volume={32}, number={10}, pages={3695--3704}, year={2026}, doi={10.1038/s41591-026-04626-w}}

@inproceedings{transmil,
  title={{TransMIL}: Transformer based Correlated Multiple Instance Learning for Whole Slide Image Classification},
  author={Zhuchen Shao and Hao Bian and Yang Chen and Yifeng Wang and Jian Zhang and Xiangyang Ji and Yongbing Zhang},
  booktitle=NIPS, volume={34}, pages={2136--2147}, year={2021}}

@misc{vigos,
  title={Seeing Before Reasoning: Decoupling Perception and Reasoning for Shortcut-Resilient Multimodal On-Policy Self-Distillation},
  author={Sihan Wang and Xiyao Liu and Lianqing Liu and Zhi Han},
  year={2026}, eprint={2606.19120}, archivePrefix={arXiv}, primaryClass={cs.LG}}

@misc{beacon,
  title={Beyond Relevance: Bayesian Evidence Acquisition for Agentic Whole-Slide Image Reasoning},
  author={Bryan Wong and Xun Xu and Huazhu Fu and Nancy F. Chen and Mun Yong Yi},
  year={2026}, eprint={2608.05757}, archivePrefix={arXiv}, primaryClass={cs.CV}}

@article{lingshu,
  title={{Lingshu}: Generalist Foundation Model for Unified Multimodal Medical Understanding and Reasoning},
  author={Weiwen Xu and Hou Pong Chan and Long Li and Mahani Aljunied and Ruifeng Yuan and Jianyu Wang and Chenghao Xiao and Guizhen Chen and Chaoqun Liu and Zhaodonghui Li and Yu Sun and Junao Shen and Chaojun Wang and Can Hu and Siwei Pan and Jie Tan and Tingyang Xu and Deli Zhao and Hao Zhang and Yu Rong},
  journal=PAMI, year={2026}, note={Early access}, doi={10.1109/TPAMI.2026.3730310}}

@misc{pathnavigate,
  title={{PathNavigate}: A Training-Free Pathology Agent with Surprise-Guided Scan and Shared Slide Memory for Whole-Slide Image {VQA}},
  author={Chunze Yang and Qidong Liu and Wenjie Zhao and Yue Tang and Jiusong Ge and Di Zhang and Jiashuai Liu and Lei Wu and Junbo Lu and Ni Zhang and Xian Wu and Zeyu Gao and Chen Li},
  year={2026}, eprint={2605.23559}, archivePrefix={arXiv}, primaryClass={cs.CV}}

@inproceedings{pathor1,
  title={{Patho-R1}: A Multimodal Reinforcement Learning-Based Pathology Expert Reasoner},
  author={Wenchuan Zhang and Penghao Zhang and Jingru Guo and Tao Cheng and Jie Chen and Shuwan Zhang and Zhang Zhang and Yuhao Yi and Hong Bu},
  booktitle={Proceedings of the AAAI Conference on Artificial Intelligence}, volume={40}, number={33}, pages={28418--28426}, year={2026}, doi={10.1609/aaai.v40i33.40071}}

@misc{opsd,
  title={Self-Distilled Reasoner: On-Policy Self-Distillation for Large Language Models},
  author={Siyan Zhao and Zhihui Xie and Mengchen Liu and Jing Huang and Guan Pang and Feiyu Chen and Aditya Grover},
  year={2026}, eprint={2601.18734}, archivePrefix={arXiv}, primaryClass={cs.LG}}
}
\clearpage
\setcounter{topnumber}{4}\setcounter{totalnumber}{6}\setcounter{dbltopnumber}{3}
\renewcommand{\topfraction}{.95}\renewcommand{\textfraction}{.05}\renewcommand{\dbltopfraction}{.95}
\renewcommand{\floatpagefraction}{.75}\renewcommand{\dblfloatpagefraction}{.75}
\twocolumn[{\centering\Large\textbf{Appendix}\par\vspace{1.0em}}]
\appendix

\noindent This appendix contains the proofs and the relation to existing objectives (\cref{sec:supp_proofs}), details of the agent (\cref{sec:supp_agent}) and of training (\cref{sec:supp_train}), the baseline reimplementations (\cref{sec:supp_base}), additional results (\cref{sec:supp_results}), and qualitative reports and case studies (\cref{sec:supp_cases}); the notation of the main paper is listed below.
Data use and ethics are stated in \cref{sec:supp_train}.

\paragraph{Notation.}
The symbols of the main paper are listed below; values in parentheses are those of the main run (\cref{tab:supp_hparams}).
\par\smallskip
{\centering\footnotesize\setlength{\tabcolsep}{2pt}
\resizebox{\linewidth}{!}{\begin{adjustbox}{max width=\linewidth}
\begin{tabular}{@{}ll@{}}
\toprule
Symbol & Meaning \\
\midrule
\multicolumn{2}{@{}l}{\emph{Agent and data}} \\
L0--L4 & overview, region, block (5$\times$), leaf (10$\times$), sub-field (40$\times$) \\
$B$ & reading budget, new L2--L4 fields per episode (64) \\
$o_t$, $s_t{=}o_{\le t}$ & observation at turn $t$; student information state \\
N-, F-, R-turn & action (where to look); field answer; report \\
$\phi$ & F-score $\log p(\text{Yes})-\log p(\text{No})$ of a field \\
$D$, $G$ & diagnosis (Yes/No); stage (N/I/M/L, 0--3) \\
$r_D$ & slide score $\log p(\text{Yes})-\log p(\text{No})$ of $D$ \\
$\hat y_v$, $\hat y^{\text{leaf}}_v$ & tumor prior of leaf $v$, low-power / leaf view \\
$z$ & privileged information (geometry, labels, diameter) \\
$\lambda$ & annotated tumor-area fraction of a node \\
$y$, $y_v$, $y_G$ & slide label, field label, stage label \\
\multicolumn{2}{@{}l}{\emph{Policies and returns}} \\
$\pi_\theta$, $\pi$ & student policy \\
$m_t$, $\omega$ & privileged EMA teacher at turn $t$; EMA rate (0.05) \\
$R$, $J(\pi)$ & return (scores the report); expected return \\
$Q^\pi$, $V^\pi$, $A^\pi$ & student action value, value, advantage \\
$d^\pi_t$, $H$, $\bar R$ & state distribution at turn $t$; horizon; return span \\
$\Delta_{\text{exec}}(t)$ & execution gap (\cref{eq:gap}); sources G1--G4 \\
$\pi^x_\alpha$ & conservative step $(1-\alpha)\pi+\alpha x$ to target $x$ \\
\multicolumn{2}{@{}l}{\emph{Verified gap projection and KL budget}} \\
$n_n$, $n_v$ & distilled / verified N-turns per trajectory (8, 4) \\
$C_t$, $a_t$ & candidate set ($|C_t|\le5$); executed action \\
$h$ & branch horizon in new reads (4) \\
$r_c$ & branch return of candidate $c$ \\
$b_t$, $\mu$ & baseline; its uniform weight (0.2) \\
$\hat A_t$, $g_t$ & estimated advantage on $C_t$; its span \\
$\delta$ & span below which the target stays $m_t$ (0.02) \\
$q^\star_t$, $\beta_t$ & projected N-turn target (\cref{eq:vgp}); its temperature \\
$\varepsilon_t$ & KL radius of turn $t$ (\cref{eq:alloc}) \\
$E$, $\bar\varepsilon$, $\varepsilon_{\max}$ & KL budget $E{=}n_v\bar\varepsilon$; $\bar\varepsilon$ (0.3); cap (1) \\
$\varepsilon_{\text{N}}$, $\varepsilon_{\text{F}}$, $\varepsilon_{\text{R}}$ & N-turn, F-answer, report radius (\cref{tab:layers}) \\
$\Gamma_t$ & gain of $q^\star_t$ over $m_t$ under $A^\pi$ \\
$\zeta$, $\sigma^2_t$, $e_t$ & concentration of $g$; $\mathrm{Var}_{m_t}A^\pi$; error of $\hat A_t$ \\
\multicolumn{2}{@{}l}{\emph{Capability-aware hint and loss}} \\
$d_S(\ell,\lambda)$ & student detection probability at level $\ell$ \\
$U(a)$, $p_{\text{CAP}}$, $\tau_c$ & CAP score (\cref{eq:cap}); CAP policy; temp.\ (0.1) \\
$q^F_f$, $q^R$ & projected F- and R-targets \\
$\mathcal{N}$, $\mathcal{F}$ & distilled N-/F-turns in \cref{eq:loss} \\
ACE & answer cross-entropy to $y_v$, $y$, $y_G$ (0.3) \\
\bottomrule
\end{tabular}
\end{adjustbox}}\par}

\section{Proofs and relation to existing objectives}
\label{sec:supp_proofs}

\paragraph{\mbox{Notation.}}
The horizon is $H$, the return $R\in[r_{\min},r_{\max}]$ with span $\bar R=r_{\max}-r_{\min}$, and $\pi$ is the current student with $Q^\pi_t$, $V^\pi_t$, $A^\pi_t=Q^\pi_t-V^\pi_t$ and state distribution $d^\pi_t$ at turn $t$.
A target $x\in\{m,q^\star\}$ acts with $x_t(\cdot\mid s)$ at turn $t$; on unverified states $q^\star_t=m_t$.
The conservative step is the per-state mixture $\pi^x_\alpha=(1-\alpha)\pi+\alpha x$, and $\Gamma_t(s)=\mathbb{E}_{q^\star_t}[A^\pi_t]-\mathbb{E}_{m_t}[A^\pi_t]$.

\paragraph{\mbox{Form of the solution of \cref{eq:vgp}.}}
Fix a verified turn and drop $t$; $A$ is zero outside $C$, $m$ has full support on the legal actions and $\varepsilon>0$.
Maximizing the linear objective $\mathbb{E}_q[A]$ over the convex set $\{q:\mathrm{KL}(q\|m)\le\varepsilon\}$ gives the stationary points $q_\eta(a)=m(a)e^{\eta A(a)}/Z(\eta)$ with $\eta=1/\beta\ge0$ and $Z(\eta)=\mathbb{E}_m[e^{\eta A}]$.
Along this path
\begin{equation}
\begin{aligned}
\tfrac{d}{d\eta}\mathbb{E}_{q_\eta}[A]&=\mathrm{Var}_{q_\eta}(A),\\
\tfrac{d}{d\eta}\mathrm{KL}(q_\eta\|m)&=\eta\,\mathrm{Var}_{q_\eta}(A),
\end{aligned}
\label{eq:supp_deriv}
\end{equation}
where the second identity follows from $\mathrm{KL}(q_\eta\|m)=\eta\,\mathbb{E}_{q_\eta}[A]-\log Z(\eta)$ and $(\log Z)'=\mathbb{E}_{q_\eta}[A]$.
Both derivatives are non-negative, so the KL grows monotonically from 0 and the tight $\eta^\star$ is found by bisection (on $\log\beta\in[-3\ln10,3\ln10]$).
As $\eta\to\infty$ the KL tends to $-\log m(A^\star)$, $A^\star=\arg\max_aA(a)$; for larger $\varepsilon$ the constraint is slack and $q^\star$ is $m$ restricted to $A^\star$ and renormalized.

\paragraph{\mbox{Per-turn properties.}}
\emph{(P1) Locally no worse than imitation:} $\mathbb{E}_{q^\star_t}[\hat A_t]\ge\mathbb{E}_{m_t}[\hat A_t]$, with equality iff $\varepsilon_t=0$ or $\hat A_t$ is constant on the support of $m_t$.
\emph{(P2) Bounded deviation:} $\mathrm{TV}(q^\star_t,m_t)\le\sqrt{\varepsilon_t/2}$, and the teacher's relative preferences among unverified actions are kept.
\emph{(P3) Reduction:} with all $\varepsilon_t=0$ the target is that of OPD.

\paragraph{\mbox{Proof of P1.}}
$\mathbb{E}_{q^\star}[A]-\mathbb{E}_m[A]=\int_0^{\eta^\star}\mathrm{Var}_{q_\eta}(A)\,d\eta\ge0$.
If $A$ is not constant on the support of $m$, $\mathrm{Var}_{q_\eta}(A)>0$ for every finite $\eta$ and $\eta^\star>0$, so the inequality is strict; if $\varepsilon=0$ or $A$ is constant there, $q^\star=m$.\nobreak\hfill$\square$

\paragraph{\mbox{Proof of P2.}}
Pinsker's inequality bounds the total-variation distance by the KL radius: $\mathrm{KL}(q^\star\|m)\le\varepsilon$ gives $\mathrm{TV}(q^\star,m)\le\sqrt{\varepsilon/2}$.
Two actions with equal advantage keep the ratio $q^\star(a)/q^\star(a')=m(a)/m(a')$; all unverified actions have $A=0$, so their relative probabilities are the teacher's.\nobreak\hfill$\square$

\paragraph{\mbox{Proof of P3.}}
With $\varepsilon_t=0$ for all $t$, $q^\star_t=m_t$ and the N-turn term of \cref{eq:loss} is the OPD loss.
If in addition the F-view is the evidence child and the F- and R-radii are 0 (\cref{tab:layers}), the whole objective is privileged OPD; EPD with $\varepsilon_{\text{N}}{=}\varepsilon_{\text{F}}{=}0$ keeps the reachable view, the report projection and ACE.\nobreak\hfill$\square$

\paragraph{\mbox{Proof of Proposition~\ref{prop:opd}.}}
(1) By the performance-difference lemma~\cite{kakade2002cpi}, the expected return satisfies $J(\pi')-J(\pi)=\sum_t\mathbb{E}_{s\sim d^{\pi'}_t}\mathbb{E}_{a\sim\pi'}[A^\pi_t(s,a)]$.
(2) For $\pi'=\pi^x_\alpha$, $\mathbb{E}_\pi[A^\pi]=0$ gives $\mathbb{E}_{\pi'}[A^\pi]=\alpha\,\mathbb{E}_x[A^\pi]$, with $|\alpha\,\mathbb{E}_x[A^\pi]|\le\alpha\bar R$.
(3) The mixture takes the same action as $\pi$ with probability at least $1-\alpha$ at every turn; coupling the two processes turn by turn gives $\mathrm{TV}(d^{\pi'}_t,d^\pi_t)\le1-(1-\alpha)^t\le\alpha t$.
(4) Replacing $d^{\pi'}_t$ by $d^\pi_t$ therefore changes term $t$ by at most $2\alpha t\cdot\alpha\bar R$; summing over $t=0,\dots,H-1$ gives $|\rho_m|\le\alpha^2H(H-1)\bar R\le\alpha^2H^2\bar R$.
(5) Finally $\mathbb{E}_m[A^\pi]=\mathbb{E}_m[Q^\pi]-V^\pi=(\max_aQ^\pi-V^\pi)-\Delta_{\text{exec}}$.\nobreak\hfill$\square$

\paragraph{\mbox{Proof of Theorem~\ref{thm:traj}.}}
(1) Apply the expansion of \cref{prop:opd} to $x=q^\star$ and $x=m$ and subtract; the first-order terms differ by $\alpha\sum_t\mathbb{E}[\Gamma_t]$ and each remainder is at most $\alpha^2H^2\bar R$.
(2) $\Gamma_t\ge0$ is P1, since $m_t$ is feasible.
(3) $\mathbb{E}_{q^\star}[A]\le\max_aA$ gives $\Gamma_t\le\max_aQ^\pi-\mathbb{E}_mQ^\pi=\Delta_{\text{exec}}(t)$; if every action is verified, $q^\star$ concentrates on the argmax as $\varepsilon_t\to\infty$ and the bound is attained.
With $\hat A=0$ outside $C_t$, the limit is the best action in $C_t$ when it has positive advantage, and the attained value is $\max_{a\in C_t}Q^\pi-\mathbb{E}_mQ^\pi\le\Delta_{\text{exec}}(t)$ if $C_t$ contains the support of $m_t$; otherwise the unverified mass of $m_t$ is kept.
(4) For any $f$, $|\mathbb{E}_qf-\mathbb{E}_mf|\le\mathrm{TV}(q,m)\,\mathrm{span}(f)$; with $f=A$ and P2 this gives $\Gamma_t\le g_t\sqrt{\varepsilon_t/2}$.
(5) The KL balls are nested in $\varepsilon_t$, so the optimum of a linear objective over them is non-decreasing.\nobreak\hfill$\square$

\paragraph{\mbox{Corollary.}} If $\alpha\le\sum_t\mathbb{E}[\Gamma_t]/(2H^2\bar R)$, a step of the same size toward $q^\star$ is no worse than toward $m$.

\paragraph{\mbox{Proof of Proposition~\ref{thm:alloc}.}}
(a) By Cauchy--Schwarz, $\sum_tg_t\sqrt{\varepsilon_t}\le\|g\|_2(\sum_t\varepsilon_t)^{1/2}$, with equality iff $\sqrt{\varepsilon_t}\propto g_t$; under $\sum_t\varepsilon_t=E$ the maximizer is $\varepsilon_t=Eg_t^2/\|g\|_2^2$ with value $\sqrt{E/2}\,\|g\|_2$.
The uniform split $\varepsilon_t=E/n_v$ has value $\sqrt{E/(2n_v)}\,\|g\|_1$, and the ratio of the two is $\zeta=\|g\|_1/(\sqrt{n_v}\|g\|_2)\in[1/\sqrt{n_v},1]$.
With the cap $\varepsilon_t\le\varepsilon_{\max}$ the KKT conditions give the water-filling solution $\varepsilon_t=\min(\varepsilon_{\max},\nu g_t^2)$ with $\nu$ chosen to spend the budget.
\Cref{eq:alloc} uses $\nu=E/\sum_{t'}g_{t'}^2$ and clips without redistributing, so it spends less than $E$ when the cap binds; with $n_v=4$ and $E=1.2$ this happens only when one turn holds more than 83\% of $\sum_tg_t^2$.
Turns with $g_t<\delta$ receive $\varepsilon_t=0$ and do not enter the sum.
(b) Expand the closed form $q_\lambda\propto m\,e^{\lambda A}$ at $\lambda=0$.
By \cref{eq:supp_deriv}, $\mathrm{KL}(q_\lambda\|m)=\lambda^2\sigma^2/2+O(\lambda^3)$ and $\mathbb{E}_{q_\lambda}A-\mathbb{E}_mA=\lambda\sigma^2+O(\lambda^2)$ with $\sigma^2=\mathrm{Var}_m(A)$.
Setting the KL to $\varepsilon$ gives $\lambda=\sqrt{2\varepsilon}/\sigma+O(\varepsilon)$ and the gain $\sqrt{2\varepsilon}\,\sigma+O(\varepsilon)$.
Maximizing $\sum_t\sqrt{2\varepsilon_t}\,\sigma_t$ under the budget is (a) with $g_t$ replaced by $\sigma_t$, so $\varepsilon_t\propto\sigma_t^2$.
Popoviciu's inequality gives $\sigma_t\le g_t/2$, with equality when $m_t$ puts half of its mass on each of the two extreme candidates.
We use $g_t^2$ rather than $\sigma_t^2$ because $g_t$ does not depend on possibly miscalibrated teacher probabilities and is what \cref{prop:err} compares with the noise.\nobreak\hfill$\square$

\begin{proposition}[Trajectory trust region]
\label{prop:tr}
$\mathrm{KL}(P^{q^\star}\|P^m)=\sum_t\mathbb{E}[\mathrm{KL}(q^\star_t\|m_t)]\le\sum_t\varepsilon_t=E$, with $P^x$ the trajectory distribution and $J(x)$ the expected return when the targets $x_t$ are executed; hence $\mathrm{TV}(P^{q^\star},P^m)\le\sqrt{E/2}$ and $|J(q^\star)-J(m)|\le\bar R\sqrt{E/2}$.
\end{proposition}
Hence $\bar\varepsilon$ bounds the deviation of the whole target trajectory from the teacher's; a fixed per-turn radius is the uniform split.

\paragraph{\mbox{Proof of Proposition~\ref{prop:tr}.}}
Write the trajectory density under $x$ as the product of the initial-state density, the transition kernels and the per-turn action probabilities $x_t(a_t\mid s_t)$.
The two trajectory distributions share the initial state and the transitions, so these factors cancel in the log-ratio and the KL chain rule leaves $\mathrm{KL}(P_{q^\star}\|P_m)=\sum_t\mathbb{E}_{s\sim d^{q^\star}_t}[\mathrm{KL}(q^\star_t\|m_t)]\le\sum_t\varepsilon_t=E$.
Pinsker gives $\mathrm{TV}(P_{q^\star},P_m)\le\sqrt{E/2}$, and $|\mathbb{E}_PR-\mathbb{E}_QR|\le\mathrm{TV}(P,Q)\,\bar R$ gives the return bound.\nobreak\hfill$\square$

\begin{proposition}[Estimation error]
\label{prop:err}
If $\hat A_t=A^\pi_t+e_t$, with $\hat g_t$, $\hat\Gamma_t$ the span and gain computed from $\hat A_t$, the true gain is at least $\hat\Gamma_t-\sqrt{\varepsilon_t/2}\,\mathrm{span}(e_t)$; it is guaranteed positive only if $\hat g_t>\mathrm{span}(e_t)$.
\end{proposition}
Hence turns with $g_t<\delta$, whose span lies below the noise level, retain the teacher target ($e_t$ is measured in \cref{sec:mech}).

\paragraph{\mbox{Proof of Proposition~\ref{prop:err}.}}
Let $\hat q$ be built from $\hat A_t=A^\pi_t+e_t$ and $\hat\Gamma_t=\mathbb{E}_{\hat q}\hat A-\mathbb{E}_m\hat A$.
Then $\mathbb{E}_{\hat q}A^\pi-\mathbb{E}_mA^\pi=\hat\Gamma_t-(\mathbb{E}_{\hat q}e-\mathbb{E}_me)$, and the last term is at most $\mathrm{TV}(\hat q,m)\,\mathrm{span}(e)\le\sqrt{\varepsilon_t/2}\,\mathrm{span}(e_t)$.
Since $\hat\Gamma_t\le\hat g_t\sqrt{\varepsilon_t/2}$, the lower bound is positive only if $\hat g_t>\mathrm{span}(e_t)$; for small radii, $\hat\Gamma_t\approx\sqrt{2\varepsilon_t}\,\hat\sigma_t$ and the condition becomes $2\hat\sigma_t>\mathrm{span}(e_t)$.
The error $e_t$ collects the $h$-read truncation, the greedy continuation and the baseline value assigned to actions outside $C_t$.\nobreak\hfill$\square$

\begin{figure}[t]
\centering
\includegraphics[width=\linewidth]{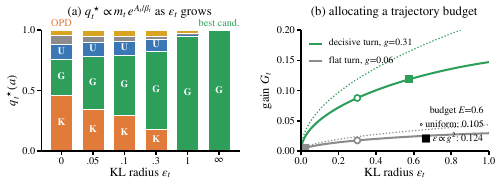}
\caption{The verified projection as a trust region around the teacher (illustrative numbers).
(a) As the radius grows, $q^\star_t$ moves from the teacher $m_t$ (OPD) to the best verified candidate.
(b) Gain $\Gamma_t$ of a decisive and a flat turn with their Pinsker bounds $g_t\sqrt{\varepsilon_t/2}$ (dotted); a fixed budget split by $g_t^2$ (squares) gains more than a uniform split (circles).}
\label{fig:supp_toy}
\end{figure}

\paragraph{\mbox{Scope of the theory.}}
(i) \Cref{thm:traj} is first-order for a policy mixture; whereas training takes KL gradient steps, the same gap that separates CPI/TRPO theory from its implementations~\cite{kakade2002cpi,trpo}.
(ii) The $H^2$ factor is loose; it fixes signs and orders and is not used to choose $\alpha$.
(iii) The branch return is a greedy $h$-read estimate of $Q^\pi$ (\cref{prop:err}).
(iv) \Cref{prop:tr} assumes given radii; in the implementation the radii of a trajectory depend on all its verified spans, so the bound holds conditionally on the realized radii.
(v) \Cref{thm:alloc}(a) establishes optimality for an upper bound and (b) is asymptotic in the radius, where the optimal quantity is $\sigma_t$ rather than $g_t$; on measured advantages $\sigma^2$ and $g^2$ allocation give the same first-order gain ($+0.033$, \cref{sec:mech}).
\Cref{fig:supp_toy} illustrates P1, P2 and \cref{thm:alloc} on a two-turn example.

\paragraph{\mbox{Relation to existing objectives.}}
\Cref{tab:objectives} compares what each objective constrains.
EPD interpolates between OPD ($\varepsilon=0$) and the best candidate the student can execute ($\varepsilon\to\infty$); the student's own continuations determine the direction of the deviation, and the trajectory budget determines its size.

\begin{table}[t]
\caption{What each objective constrains. EPD uses the closed form of KL-regularized RL, but the constrained object is the deviation of the target from a privileged teacher.}
\label{tab:objectives}
\centering
\setlength{\tabcolsep}{3pt}
\resizebox{\linewidth}{!}{\begin{adjustbox}{max width=\linewidth}
\begin{tabular}{@{}llll@{}}
\toprule
Method & Anchor of the target & Deviation signal & Constraint \\
\midrule
Privileged OPD / GKD~\cite{agarwal2024onpolicydistillationlanguagemodels} & teacher $m_t$ & -- & none ($=$ EPD at $\varepsilon=0$) \\
TRPO / PPO~\cite{trpo,schulman2017proximalpolicyoptimizationalgorithms} & $\pi_{\text{old}}$ & return & size of the parameter update \\
REPS / MPO / AWR~\cite{abdolmaleki2018mpo,peng2019advantageweightedregressionsimplescalable,peters2010reps} & $\pi_{\text{old}}$ & return & KL to $\pi_{\text{old}}$ \\
GRPO (outcome reward)~\cite{shao2024deepseekmathpushinglimitsmathematical} & $\pi$ & group-normalized outcome & clipping; no privileged direction \\
EPD & privileged teacher $m_t$ & student branches & $\mathrm{KL}(q\|m_t)\le\varepsilon_t$, $\sum_t\varepsilon_t=E$, $\varepsilon_t\propto g_t^2$ \\
\bottomrule
\end{tabular}
\end{adjustbox}}
\end{table}

\FloatBarrier
\section{Agent details}
\label{sec:supp_agent}

\paragraph{Pyramid.}
\Cref{tab:supp_levels} lists the five levels.
L1 regions are rectangles between the root and the scan blocks, aligned with the $2{\times}2$ block grid and nested up to 12 times; the F-turn input of an L4 sub-field is its leaf together with the sub-field.
After an L4 read the agent returns to the parent leaf automatically.

\paragraph{Labels.}
All labels come from the lesion annotations.
The quantity $\lambda$ is the annotated tumor-area fraction of a node.
A leaf is positive ($y_v{=}1$) if $\lambda\ge0.1$ or it holds $\ge$10\% of a lesion, negative if $\lambda=0$, and unlabeled otherwise; a higher field is positive if one of its leaves is and negative if all are lesion-free; a sub-field takes the label of its leaf.
The stage label $y_G$ follows the largest lesion diameter with the 0.2 and 2\,mm cut-offs.

\paragraph{Actions, budget and masking.}
The 31 actions are \texttt{A}--\texttt{P} (enter a child), \texttt{W}/\texttt{X}/\texttt{Y}/\texttt{Z} (pan, L2/L3 only), \texttt{1}--\texttt{8} (jump to the $k$-th suspicious mark: an L2/L3 field with $\phi>\tau$ that has not been confirmed at higher power, ranked by score), \texttt{U}, \texttt{R} and \texttt{S}.
Only new fields consume budget.
The mask excludes fields that were left and not read since (closed), fully read subtrees, panning off the slide, \texttt{U} at depth $\le1$, \texttt{R} at depth $\le2$ and \texttt{S} before four reads.
An episode ends on \texttt{S}, when the budget is spent, after $4B=256$ turns or when no legal action remains.

\paragraph{Observation.}
An N-turn receives three inputs.
(1) The overview with an evidence map: read fields at L2 and above are colored red or blue by $\mathrm{sig}(\phi)$, unconfirmed suspicious fields carry an orange \#$k$ and the current view a yellow frame.
(2) The current view, with letter boxes only on legal children (black for unread, gray for read).
(3) A text memory with the path, resolution and level, the last 8 findings, the unconfirmed suspicious list, the current largest measured diameter, a phase cue, the remaining budget, and, for every option, its unread tissue, whether it was read and its probe prior $\hat y_v$.
The phase cue is REPORT when at most two reads remain, DELINEATE (with the measurement) once an L4 positive exists, CONFIRM when a jump candidate exists or the current view is suspicious, and SURVEY otherwise.

\paragraph{Survey and probes.}
The survey reads the 16 tissue leaves with the highest $\hat y_v$, one read and one F-turn each, then returns to the overview; it produces no N-turns, but its F-turns may enter the F loss.
The prior $\hat y_v$ is computed before the episode for every tissue leaf: the frozen S0 reader is run once on the leaf's crop of its L2 scan-block image ($\approx$5$\times$, about $512^2$ pixels), and a linear probe (standardization, PCA to 128 dimensions, logistic regression with $C=0.05$) maps its last-token hidden state to a tumor score.
The probe is fitted on cells of the training slides (lesion cells of tumor slides against cells of normal slides), with 5-fold slide-level cross-fitting on the training slides.
On the test slides this costs one reader pass per tissue leaf (mean 94, median 87, range 18--302), outside the budget of 64 fields; every trained arm and every zero-shot policy receives the same $\hat y_v$.
The leaf probe $\hat y^{\text{leaf}}_v$ is a logistic regression on the 32 principal components of pooled hidden states of the leaf view, fitted on training leaves with lesion fraction $\ge0.10$ as positives; the R-turn prompt adds its maximum, top-3 mean and count above 0.5 over the leaves the agent has read.

\paragraph{Measurement.}
The tool clusters, by 4-adjacency on the leaf grid, the L3 leaves with $\phi>\tau$ ($\tau=0$) and the leaves with a positive L4 sub-field.
The diameter is the bounding-box diagonal of a cluster's positive sub-fields (of the whole leaf when it has none).
During training the memory uses $\tau$; the reported diameter, $\kappa_{\text{meas}}$ and MAE use $\tau_{\text{neg}}$, the 0.995 quantile of the F-scores on negative training slides over the last three steps.
In evaluation-only processes (CAMELYON17, the budget sweep) this cache is empty and $\tau_{\text{neg}}$ falls back to $\tau$.

\paragraph{Report.}
The R-turn gives $D$ and, in a separate forward pass, $G$.
The evidence fields are the highest-scoring L3/L4 fields of the evidence map; they are read from memory, not generated.
We also log max$_f$, the largest single-field F-score, as an alternative slide readout.

\begin{table}[t]
\caption{Pyramid levels of the slide environment.}
\label{tab:supp_levels}
\centering\small
\setlength{\tabcolsep}{4pt}
\begin{adjustbox}{max width=\linewidth}
\begin{tabular}{@{}llll@{}}
\toprule
Level & Content & Scale & Render \\
\midrule
L0 & tissue bounding box (overview) & -- & 768\,px \\
L1 & region, nested $\le$12 times & -- & 1024\,px \\
L2 & scan block of $2{\times}2$ leaves & $\approx$5$\times$ & 1024\,px \\
L3 & leaf, 1.64\,$\mu$m/px & $\approx$10$\times$ & 1024\,px \\
L4 & $4{\times}4$ sub-fields of a leaf, 0.41\,$\mu$m/px & $\approx$40$\times$ & 1024\,px \\
\bottomrule
\end{tabular}
\end{adjustbox}
\end{table}

\FloatBarrier
\section{Training details}
\label{sec:supp_train}

\paragraph{Stages.}
S0 merges a tile-level LoRA field reader (trained on labeled training leaves) into Qwen3-VL-8B.
S1 trains a new LoRA by behavior cloning of a scripted protocol $\pi_{\text{script}}$ that uses the priors $\hat y_v$, $\hat y^{\text{leaf}}_v$ but no label of the slide: the expert acts, the loss is the action cross-entropy with label smoothing 0.1 spread over legal actions, and F- and R-turns are distilled as in OPD; 24 steps, learning rate $3\times10^{-5}$, 6 updates per step, 48 N-states per trajectory, no survey.
$\pi_{\text{script}}$ zooms from a suspicious unconfirmed leaf into its child with the highest $\hat y^{\text{leaf}}_v$, enters the leaf with the highest $\hat y_v$ from a suspicious block, jumps to \#1 once at most $B/2$ reads remain, pans toward unread neighbors of a confirmed lesion in the DELINEATE phase, and otherwise enters the child with the most unread tissue, or goes up or stops.
S2 trains every arm from the same S1 adapter for 45 steps and then continues for 45 more steps from the 45-step adapter; at the continuation the EMA teacher, the AdamW state, a 5-step warm-up and $d_S$ are reset.

\paragraph{Algorithm.}
Algorithm~1 summarizes one S2 step.

\begin{figure}[t]
\noindent\fbox{\begin{minipage}{0.96\linewidth}\small
\textbf{Algorithm 1:} one EPD step\\
\emph{Input:} student $\pi_\theta$, EMA teacher $\bar\theta$, $d_S$, training slides.
\begin{enumerate}[leftmargin=1.2em,itemsep=0pt,topsep=2pt]
\item Sample 8 slides (4 positive) and $K=2$ rollouts each at temperature 1: survey of 16 leaves, then $\pi_\theta$ up to $B=64$ reads.
\item Refit $d_S$ on the F-turns of positive slides of the last 4 steps.
\item Per trajectory: pick $n_n=8$ N-turns (the last and 7 at random); teacher $m_t=\bar\theta(\cdot\mid s_t,\text{CAP hint})$; verify $n_v=4$ (the 3 largest $\mathrm{JSD}(m_t,\pi_t)$ and the last).
\item For each verified $t$ and $c\in C_t$: clone, execute $c$, continue greedily for $h=4$ new reads, report, $r_c=\log p(D{=}y)+\tfrac12\log p(G{=}y_G)$; compute $\hat A_t$, $g_t$.
\item $\varepsilon_t=\min(1,1.2\,g_t^2/\sum g^2)$, $q^\star_t$ by \cref{eq:vgp} ($q^\star_t=m_t$ if $g_t<\delta$ or unverified).
\item Up to $n_f=4$ F-turns at L2--L4 ($|\phi|\le2$ first) on the student's field $v$: reachable teacher view $w^\star=\arg\max_w\log p_{\bar\theta}(y_v\mid v,w)$, then VGP with return $\mathbb{1}[a{=}y_v]$, radius 0.3.
\item R-turn: VGP of the labeled teacher for $D$ (return $\mathbb{1}[a{=}y]$) and $G$ (return $-|a-y_G|/3$, stages indexed 0--3), radius 0.3.
\item Update 1: first half of the N-entries, JSD$_{0.5}$, AdamW, EMA. Update 2: second half with the F and R terms and $0.3\,\mathrm{CE}_{\text{label}}$, AdamW, EMA ($\omega=0.05$).
\end{enumerate}
\emph{Inference:} greedy, survey then policy; no teacher, CAP, $d_S$ or labels.
\end{minipage}}
\end{figure}

\paragraph{Field and report targets.}
The reachable views of an F-turn are children of the student's field: the evidence child (largest lesion fraction), the child with the highest $\hat y_v$, or a child already read.
The teacher sees the one on which the EMA teacher reads the field label best (\cref{eq:vgp} with $\varepsilon=\infty$); the student still sees only its own field.
The F-answer projection then uses the return $\mathbb{1}[a{=}y_v]$ for the student's field $v$ and radius 0.3, which moves the target toward the field label where the teacher errs; up to $n_f=4$ F-turns per trajectory from L2--L4 are distilled, uncertain ($|\phi|\le2$) first.
The report projection applies \cref{eq:vgp} to diagnosis and stage with the returns of \cref{tab:layers} and radius 0.3.

\paragraph{Detection model and CAP.}
The detection model $d_S(\ell,\lambda)$ consists of one logistic regression per level $\ell\in\{1,\dots,4\}$ on $[1,\log_{10}(\lambda+10^{-3})]$, with $\lambda$ the lesion fraction of the field (of the sub-field at L4).
The samples are the F-turns at L1 and below on positive training slides of the last 4 steps, labeled by $\phi>\tau$.
It is fitted by ridge IRLS around the prior (intercept, slope) $=(3,2)$ with the slope clipped at $\ge0$, and a level is refit only with at least 20 samples of both classes.
At the last step of the seed-7 run the fits are $(0.19,1.12)$ at L1, $(0.34,1.67)$ at L2, $(4.44,2.87)$ at L3 and $(3.91,2.34)$ at L4: a leaf with 1\% tumor is detected with probability 0.24 at L3, while a region that is entirely tumor reaches only 0.55 at L1.
CAP relies only on geometry and requires no image forward pass.
On positive slides the top-2 CAP actions are drawn in the teacher's view as green boxes with the text ``best next moves for you: X, Y''; on negative slides the hint asks to check the most suspicious tissue.
Using the CAP value $U$ directly as the advantage, instead of the executed returns, causes the policy to stop early (AUROC 0.50--0.64, about 12 reads).

\begin{table}[t]
\caption{Hyper-parameters of EPD (\cref{tab:main}).}
\label{tab:supp_hparams}
\centering
\setlength{\tabcolsep}{3pt}
\resizebox{\linewidth}{!}{\begin{adjustbox}{max width=\linewidth}
\begin{tabular}{@{}ll@{}}
\toprule
Parameter & Value \\
\midrule
Base / adapter & Qwen3-VL-8B-Instruct + S0 reader; LoRA rank 64, dropout 0 \\
S1 & BC, 24 steps, lr $3\times10^{-5}$, 6 updates/step, 48 N-states, LS 0.1 \\
S2 steps & 45 + 45 \\
Rollouts per step & 8 slides (4/4) $\times\,K=2$, temperature 1 \\
lr / EMA $\omega$ / JSD weight / updates & $10^{-5}$ / 0.05 / 0.5 / 2 \\
Budget $B$ / turn cap / survey & 64 / 256 / 16 \\
$n_n$ / $n_v$ / $h$ / $|C_t|$ & 8 / 4 / 4 / $\le5$ \\
$\bar\varepsilon$ / $\varepsilon_{\max}$ / $\delta$ / $\mu$ & 0.3 / 1 / 0.02 / 0.2 \\
CAP $\tau_c$ / $d_S$ window & 0.1 / last 4 steps \\
$n_f$ / F-view & 4 / reachable (best) \\
F-answer / R radius / ACE weight & 0.3 / 0.3 / 0.3 \\
Measurement $\tau$ / $\tau_{\text{neg}}$ & 0 / 0.995 quantile on negatives, last 3 steps \\
\bottomrule
\end{tabular}
\end{adjustbox}}
\end{table}

\begin{table}[t]
\caption{Training cost of a 90-step run on one A800, measured from the step logs. In a continuation step of EPD, rollouts take 353\,s, the teacher 31\,s and the branches 386\,s. At test time an EPD episode takes 32\,s per slide on one A800 with 16 slides batched (ViGOS 39\,s, RKL-OPD 40\,s, GRPO 5\,s; CAMELYON16 test, seeds 7/53/61); the prior $\hat y_v$ adds one low-power reader pass per tissue leaf (mean 94 per test slide), computed once per slide and shared by all arms.}
\label{tab:supp_cost}
\centering\small
\setlength{\tabcolsep}{4.5pt}
\begin{adjustbox}{max width=\linewidth}
\begin{tabular}{@{}lccc@{}}
\toprule
Method & s/step (1st / 2nd 45) & GPU$\cdot$h & relative \\
\midrule
EPD & 1144 / 988 & 26.7 & 1.73$\times$ \\
EPD, $\varepsilon_{\text{F}}{=}0$ & 1153 / 971 & 26.6 & 1.73$\times$ \\
EPD, $\varepsilon_{\text{N}}{=}\varepsilon_{\text{F}}{=}0$ & 696 / 534 & 15.4 & 1.00$\times$ \\
OPD-V & 723 / 703 & 17.9 & 1.16$\times$ \\
ViGOS & 679 / 682 & 17.0 & 1.10$\times$ \\
OPSD & 699 / 691 & 17.3 & 1.12$\times$ \\
Med-OPD & 699 / 676 & 17.2 & 1.12$\times$ \\
RKL-OPD & 686 / 680 & 17.1 & 1.11$\times$ \\
GRPO & 397 / 184 & 7.3 & 0.47$\times$ \\
GRPO + lesion reward & 427 / 184 & 7.6 & 0.49$\times$ \\
GiGPO & 330 / 184 & 6.4 & 0.42$\times$ \\
\bottomrule
\end{tabular}
\end{adjustbox}
\end{table}

\paragraph{Hyper-parameters and cost.}
\Cref{tab:supp_hparams} lists the settings of the main run; every arm uses them, except for the targets that it modifies.
\Cref{tab:supp_cost} gives the measured cost.
All extra cost comes from the branches (64 verified states per step, at most 5 candidates, $h=4$), which account for 39\% of a continuation step; the teacher forward pass takes about 30\,s per step.
The 90-step EPD run costs 26.7 GPU$\cdot$h on A800, $1.73\times$ the cost of EPD with $\varepsilon_{\text{N}}{=}\varepsilon_{\text{F}}{=}0$ and about $1.5\times$ the OPD baselines.
All experiments ran on 32 A800 GPUs, one GPU per training run.
The seeds (7, 29, 41, 53, 61, 83 for the agents, 7/17/29 for MIL) are random integers below 100.

\paragraph{Reproducibility.}
Training and rollouts use PyTorch 2.10 (CUDA 12.9), Transformers 5.5.4 and PEFT 0.18.1 in bfloat16 with FlashAttention-2, and AdamW without weight decay with the gradient norm clipped at 1.0; the zero-shot VLMs and the training-free agents run on vLLM 0.19, and slides are read with OpenSlide and TiffSlide.
The 200 training and 48 development slides of C16 are a split of the 270 official training slides, stratified by label and center with a fixed seed; the other 22 slides enter no reported number.
The S0 reader, the probes and $d_S$ are fitted on training slides only, the training length and the MIL epochs are selected on the development slides, and the 129 test slides and C17 are used only for the final evaluation.
Every test result is computed by fixed scripts from the saved trajectories; the code, the slide lists, the trained adapters and these trajectories will be released at \url{https://github.com/shipinboluo/EPD}.

\paragraph{Data and ethics.}
We use only the public, de-identified CAMELYON16 and CAMELYON17 releases~\cite{bejnordi2017camelyon16,bandi2019camelyon17} under their CC0 license: the whole-slide images, the slide labels and the lesion annotations of the organizers.
The slides were collected retrospectively; the collection was approved by the local ethics committee (Commissie Mensgebonden Onderzoek regio Arnhem-Nijmegen, 2016-2761), which waived informed consent, and the images were de-identified before release~\cite{bejnordi2017camelyon16}.\footnote{G.~Litjens \etal, ``1399 H\&E-stained sentinel lymph node sections of breast cancer patients: the CAMELYON dataset,'' \emph{GigaScience} 7(6):giy065, 2018.}
We collected no new data from human subjects and had no access to patient identities or clinical records; as a secondary analysis of public, de-identified data, this work underwent no additional ethics review; the artifacts we will release (slide lists, adapters, trajectories) refer to slides only by their public identifiers.
Clinical use would require validation on further organs and sites and review by pathologists (\cref{sec:limits}).

\paragraph{Privileged information.}
\Cref{tab:supp_priv} lists where privileged information enters.
Only the F-answer and report projections and ACE move a target toward a label, and the projections do so inside a KL ball of radius 0.3; the F-answer return of an L4 sub-field uses the label of its leaf.

\begin{table}[t]
\caption{Use of privileged information.}
\label{tab:supp_priv}
\centering
\setlength{\tabcolsep}{3pt}
\resizebox{\linewidth}{!}{\begin{adjustbox}{max width=\linewidth}
\begin{tabular}{@{}lll@{}}
\toprule
Component & Privileged input & Becomes a target? \\
\midrule
S0 reader, probes $\hat y_v$, $\hat y^{\text{leaf}}_v$ & training leaf labels & no; image input only at test time \\
S1 script & none (uses $\hat y_v$, $\hat y^{\text{leaf}}_v$) & yes (BC) \\
$d_S$, CAP & lesion fraction and geometry & no; teacher hint and one candidate \\
N-turn teacher $m_t$ & CAP top-2 / negative-slide text & only through the projection \\
Branch returns $r_c$ & $y$, $y_G$ & no; they score student executions \\
Reachable F-view & evidence sub-field, field labels & no; restricted to reachable views \\
F-answer projection & field label $y_v$ & yes, within KL 0.3 \\
Report projection & $y$, $y_G$, diameter & yes, within KL 0.3 \\
ACE & $y_v$, $y$, $y_G$ & yes, weight 0.3 \\
Inference & none & -- \\
\bottomrule
\end{tabular}
\end{adjustbox}}
\end{table}

\FloatBarrier
\section{Baselines}
\label{sec:supp_base}

\paragraph{Trained arms.}
All trained arms start from the S1 adapter, use the survey and the probe prior, and train for 45 + 45 steps; only the targets differ.
EPD, $\varepsilon_{\text{N}}{=}\varepsilon_{\text{F}}{=}0$ keeps the CAP-hinted teacher, the reachable F-view, the report projection and ACE; EPD, $\varepsilon_{\text{F}}{=}0$ adds the N-turn projection.
\emph{GRPO} (as in Med-R1~\cite{medr1}) replaces the N-turn target by an outcome reward, correctness of $D$ plus $0.5\times$ an ordinal stage score minus $0.002$ per read, normalized within the $K$ rollouts of a slide; F- and R-turns are distilled with the reachable view and report projection.
\emph{GRPO + lesion reward} adds $0.5\min(1,n_+/4)$ for $n_+$ positive fields read, in the spirit of AdaptivePath~\cite{chen2026agenticvisualreasoningwholeslide}.
\emph{GiGPO}~\cite{gigpo} adds to the GRPO episode advantage a step-level advantage: N-turns of different rollouts that reach the same agent state (same stack, read fields and reads used) form an anchor group, and their discounted returns ($\gamma=0.95$) are normalized within the group.
The OPD baselines use their published configurations without ACE, report projection or reachable view.
\emph{OPD-V}~\cite{opdv}: the teacher sees a masked auxiliary view and the loss is weighted by the student's log-probability gap; lesion hint.
\emph{ViGOS}~\cite{vigos}: the teacher is the frozen initialization with a label hint, forward KL.
\emph{OPSD}~\cite{opsd}: the F-turn teacher sees the student's field and the label hint, JSD.
\emph{Med-OPD}~\cite{qian2026medopdimprovingmedicalvisionlanguage}: label hint, pixel-level weighting and a softmax over sibling trajectories, reverse KL.
\emph{RKL-OPD}~\cite{ttopd}: privileged OPD with the divergence replaced by reverse KL.

\paragraph{Zero-shot VLMs.}
Qwen3-VL-8B/32B, MedGemma-27B, MedGemma-1.5-4B, Lingshu-32B and Patho-R1-7B act directly as the policy in the same environment (actions, budget 64, survey and probe prior), served with vLLM and decoded greedily.

\paragraph{Training-free agents.}
PathAgent~\cite{chen2025pathagentinterpretableanalysiswholeslide} and PathNavigate~\cite{pathnavigate} are reimplemented with open models and our budget of 64 fields: Patho-R1-7B as the perceptor, Qwen3-4B-Instruct-2507 as the executor, and PLIP/CONCH features for retrieval.
BEACON~\cite{beacon} follows its released defaults (25 retrieved candidates, 5 reads per round, at most 5 rounds, PLIP retrieval, expected-information-gain selection and an evidence-sufficiency controller); Qwen3-4B-Instruct-2507 replaces both the Qwen3-Reranker-4B scorer and the Qwen3-4B controller.
All three remain at 0.51--0.55 AUROC on CAMELYON16.
The released code of PathAgent, BEACON and GIANT~\cite{buckley2026navigatinggigapixelpathologyimages} (five runs per slide), run with Qwen3-VL-32B (FP8 for GIANT) in place of the closed API models, reaches 0.565, 0.627 and 0.487; every training-free agent is below the S1 initialization (0.647), so this environment requires a trained policy.

\paragraph{Whole-slide MIL.}
ABMIL~\cite{abmil} and TransMIL~\cite{transmil} are trained on CONCH~\cite{conch} or Midnight~\cite{midnight} features of all tissue tiles of the 200 training slides with seeds 7/17/29, and output only a slide score; \cref{sec:supp_mil} evaluates them at restricted tile budgets.
For localization, instance scores are max-pooled to the L3 leaf grid so that localization is measured at the agent's granularity.

\FloatBarrier
\section{Additional results}
\label{sec:supp_results}

\subsection{Main results}
\label{sec:supp_mainres}

\paragraph{Metrics.}
\Cref{sec:exp} defines the task-specific metrics; per-seed AUROC is in \cref{tab:supp_seed3}.
Se@95Sp and Sp@95Se are the sensitivity at 95\% specificity and the specificity at 95\% sensitivity, and ECE is the 10-bin expected calibration error of $\sigma(r_D)$, all from the slide score $r_D$.
AUROC$_{\text{mi}}$ uses the 27 micro-metastatic slides; hit@1 counts a hit when the top evidence field intersects an annotated lesion polygon.
For the lesion recall, annotated lesions are binned by diameter; a lesion is found when a read L3 field with F-score at or above the threshold intersects it, any other connected region of such fields counts as one false-positive field, and the threshold is the lowest one with at most one false-positive field per slide on average.
Reads count the new fields, survey included, and L4 the subset read at L4.
On C17, slides with isolated tumor cells only are excluded from the AUROC, since pN staging counts them as node-negative (pN0(i+)); \cref{tab:supp_c17} also gives the AUROC with them counted as positive.
pN $\kappa$ is the patient-level quadratic-weighted $\kappa$ of the pN stage.

\paragraph{Slide-level metrics.}
\Cref{tab:supp_extra} extends the CAMELYON16 columns of \cref{tab:main} for the trained arms.
EPD ranks first on every metric: AUROC against macro- and against micro-metastatic slides, sensitivity at 90\% and 95\% specificity (0.728 and 0.578, against at most 0.619 and 0.463 for the trained baselines), Brier score and calibration error, and also AUPRC (0.858, at most 0.811 for the trained baselines), specificity at 95\% sensitivity (0.438, at most 0.383), balanced accuracy at $P(\text{Yes})=0.5$ (0.815, at most 0.784), the $\kappa$ of the stage written in the report (0.664, at most 0.617) and the slide AUROC of its highest-scoring field (0.906, at most 0.896).

\begin{table*}[t]
\caption{\textbf{Slide-level metrics} on CAMELYON16 test (90 steps, mean over seeds 7/53/61; 19 macro- and 27 micro-metastatic slides by the largest lesion). Brier, 10-bin ECE and balanced accuracy use $P(\text{Yes})=\sigma(r_D)$, the last at $P(\text{Yes})=0.5$; Sp@95Se: fraction of negative slides below the threshold that keeps 95\% sensitivity; report $\kappa$: quadratic-weighted $\kappa$ of the stage written in the report; max-field AUROC: slide AUROC with the highest field score as the slide score.}
\label{tab:supp_extra}
\centering\footnotesize
\setlength{\tabcolsep}{3.5pt}
\begin{adjustbox}{max width=\linewidth}
\begin{tabular}{@{}lcccccccccccc@{}}
\toprule
& & \multicolumn{2}{c}{AUROC vs.\ neg.} & & \multicolumn{2}{c}{Se@Sp} & Sp@Se & bal. & & & report & max-field \\
\cmidrule(lr){3-4}\cmidrule(lr){6-7}
Method & AUROC & macro & micro & AUPRC & 90\% & 95\% & 95\% & acc. & Brier$\downarrow$ & ECE$\downarrow$ & $\kappa$ & AUROC \\
\midrule
S1 BC (initialization) & .647 & .873 & .500 & .612 & .347 & .347 & .125 & .583 & .238 & .179 & .311 & .629 \\
GRPO & .817 & .956 & .718 & .759 & .585 & .408 & .208 & .740 & .223 & .209 & .558 & .621 \\
GRPO + lesion & .822 & .957 & .725 & .765 & .619 & .374 & .229 & .778 & .185 & .178 & .611 & .643 \\
GiGPO & .809 & .956 & .703 & .761 & .612 & .374 & .254 & .737 & .195 & .174 & .554 & .637 \\
OPD-V & .842 & .969 & .752 & .798 & .565 & .408 & .217 & .500 & .434 & .473 & .585 & .704 \\
ViGOS & .847 & .973 & .763 & .811 & .571 & .442 & .383 & .784 & .168 & .134 & .617 & .654 \\
OPSD & .838 & .972 & .747 & .801 & .585 & .422 & .254 & .668 & .223 & .240 & .611 & .849 \\
Med-OPD & .816 & .977 & .698 & .794 & .599 & .415 & .117 & .577 & .242 & .274 & .565 & .896 \\
RKL-OPD & .852 & .970 & .772 & .809 & .605 & .463 & .300 & .585 & .334 & .379 & .612 & .642 \\
\midrule
EPD, $\varepsilon_{\text{N}}{=}\varepsilon_{\text{F}}{=}0$ & .843 & .959 & .758 & .803 & .585 & .483 & .300 & .772 & .184 & .157 & .614 & .859 \\
EPD, $\varepsilon_{\text{F}}{=}0$ & .848 & .972 & .757 & .824 & .619 & .503 & .212 & .779 & .186 & .172 & .593 & .855 \\
\textbf{EPD} & \textbf{.888} & \textbf{.982} & \textbf{.819} & \textbf{.858} & \textbf{.728} & \textbf{.578} & \textbf{.438} & \textbf{.815} & \textbf{.147} & \textbf{.117} & \textbf{.664} & \textbf{.906} \\
\bottomrule
\end{tabular}
\end{adjustbox}
\end{table*}

\begin{table}[t]
\caption{\textbf{AUROC per seed} of the trained arms of \cref{tab:main} (CAMELYON16 test, 90 steps).}
\label{tab:supp_seed3}
\centering\small
\setlength{\tabcolsep}{4pt}
\begin{adjustbox}{max width=\linewidth}
\begin{tabular}{@{}lcccc@{}}
\toprule
Method & seed 7 & seed 53 & seed 61 & mean \\
\midrule
GRPO & .820 & .816 & .814 & .817{\scriptsize$\pm$.003} \\
GRPO + lesion & .825 & .819 & .821 & .822{\scriptsize$\pm$.003} \\
GiGPO & .823 & .777 & .828 & .809{\scriptsize$\pm$.028} \\
OPD-V & .836 & .853 & .836 & .842{\scriptsize$\pm$.010} \\
ViGOS & .859 & .837 & .846 & .847{\scriptsize$\pm$.011} \\
OPSD & .829 & .843 & .843 & .838{\scriptsize$\pm$.008} \\
Med-OPD & .843 & .788 & .816 & .816{\scriptsize$\pm$.027} \\
RKL-OPD & .844 & .854 & .859 & .852{\scriptsize$\pm$.007} \\
\midrule
EPD, $\varepsilon_{\text{N}}{=}\varepsilon_{\text{F}}{=}0$ & .833 & .844 & .851 & .843{\scriptsize$\pm$.009} \\
EPD, $\varepsilon_{\text{F}}{=}0$ & .847 & .847 & .851 & .848{\scriptsize$\pm$.003} \\
\textbf{EPD} & \textbf{.883} & \textbf{.910} & \textbf{.871} & \textbf{.888}{\scriptsize$\pm$.020} \\
\bottomrule
\end{tabular}
\end{adjustbox}
\end{table}

\paragraph{Paired bootstrap.}
\Cref{tab:supp_seed3} lists the AUROC of every trained arm per seed; EPD ranks first at every seed.
\Cref{tab:supp_boot} lists all paired comparisons behind \cref{sec:main} (4000 slide resamples, one-sided $p=P(\Delta\le0)$).
The ensemble ranks and averages the per-seed $r_D$ before computing AUROC, so it differs from the seed mean of \cref{tab:main}.
All 30 per-seed differences are positive; 19 of the 24 per-seed comparisons with the eight baselines have $p<0.05$, and every ensemble comparison has $p<0.05$.

\begin{table}[t]
\caption{\textbf{Paired bootstrap} on CAMELYON16 test: $\Delta$ AUROC ($p$). Ensembles over seeds 7/53/61 (EPD .902, $\varepsilon_{\text{F}}{=}0$ .854, $\varepsilon_{\text{N}}{=}\varepsilon_{\text{F}}{=}0$ .851, RKL-OPD .866, ViGOS .851).}
\label{tab:supp_boot}
\centering\small
\setlength{\tabcolsep}{3pt}
\resizebox{\linewidth}{!}{\begin{adjustbox}{max width=\linewidth}
\begin{tabular}{@{}lcccc@{}}
\toprule
EPD vs. & ensemble & seed 7 & seed 53 & seed 61 \\
\midrule
$\varepsilon_{\text{F}}{=}0$ & +.048 (.002) & +.035 (.015) & +.064 (.014) & +.019 (.12) \\
$\varepsilon_{\text{N}}{=}\varepsilon_{\text{F}}{=}0$ & +.051 (.001) & +.050 (.004) & +.066 (.009) & +.020 (.14) \\
RKL-OPD & +.037 (.047) & +.039 (.019) & +.056 (.032) & +.012 (.35) \\
ViGOS & +.052 (.002) & +.024 (.094) & +.073 (.007) & +.025 (.12) \\
OPD-V & +.051 (.009) & +.047 (.004) & +.057 (.028) & +.035 (.10) \\
OPSD & +.061 (.007) & +.054 (.018) & +.067 (.019) & +.028 (.11) \\
Med-OPD & +.087 ($<$.001) & +.039 (.015) & +.122 (.001) & +.054 (.015) \\
GRPO & +.082 ($<$.001) & +.063 (.001) & +.094 (.004) & +.056 (.008) \\
GRPO + lesion & +.074 (.001) & +.057 (.002) & +.091 (.006) & +.049 (.021) \\
GiGPO & +.088 ($<$.001) & +.060 (.002) & +.133 ($<$.001) & +.042 (.033) \\
\bottomrule
\end{tabular}
\end{adjustbox}}
\end{table}

\paragraph{CAMELYON17.}
\Cref{tab:supp_c17} gives the per-center AUROC and the staging metrics.
EPD reaches at least 0.825 AUROC on every center (0.792 with $\varepsilon_{\text{N}}{=}\varepsilon_{\text{F}}{=}0$, 0.742--0.764 for the trained baselines), and its top evidence fields lie on a lesion most often (0.653).
It also has the highest AUPRC (0.868 vs.\ at most 0.819) and sensitivity at 95\% specificity (0.710 vs.\ at most 0.637), and our three arms reach 0.560--0.631 pN $\kappa$ against at most 0.458 for the trained baselines.
The evid.\ and MAE columns are computed on the 50 annotated slides.

\begin{table*}[t]
\caption{\textbf{CAMELYON17} (500 slides, five centers C0--C4, 90 steps; trained rows are means over seeds 7/53/61, zero-shot and training-free rows are single runs). AUROC, AUPRC and Se@95Sp (sensitivity at 95\% specificity) exclude slides with isolated tumor cells only; ``ITC pos.'' counts isolated tumor cells as positive; pN $\kappa$ is the patient-level quadratic-weighted $\kappa$ with the stage from the grid threshold or the measured diameter.}
\label{tab:supp_c17}
\centering\footnotesize
\setlength{\tabcolsep}{3.15pt}
\begin{adjustbox}{max width=\linewidth}
\begin{tabular}{@{}lcccccccccccc@{}}
\toprule
Method & AUROC & AUPRC & Se@95Sp & AUROC (ITC pos.) & C0 & C1 & C2 & C3 & C4 & pN $\kappa$ (grid / meas.) & evid. & MAE (mm) \\
\midrule
\textbf{EPD} & .899 & \textbf{.868} & \textbf{.710} & .811 & .940 & .849 & .825 & .944 & .924 & .574 / .560 & \textbf{.653} & 1.46 \\
EPD, $\varepsilon_{\text{F}}{=}0$ & .897 & .860 & .664 & .812 & .951 & .836 & .788 & .963 & .927 & .640 / .591 & .633 & 1.27 \\
EPD, $\varepsilon_{\text{N}}{=}\varepsilon_{\text{F}}{=}0$ & .892 & .849 & .639 & .809 & .922 & .843 & .792 & .963 & .919 & .687 / .631 & .600 & 1.15 \\
GRPO & .850 & .788 & .557 & .761 & .873 & .804 & .742 & .906 & .914 & .303 / .254 & .453 & 4.34 \\
GRPO + lesion & .854 & .790 & .564 & .766 & .879 & .808 & .747 & .913 & .911 & .553 / .340 & .467 & 4.35 \\
GiGPO & .846 & .792 & .578 & .758 & .866 & .797 & .743 & .896 & .918 & .613 / .393 & .460 & 4.35 \\
OPD-V & .866 & .819 & .600 & .775 & .907 & .799 & .764 & .919 & .935 & .525 / .000 & .453 & 6.44 \\
ViGOS & .859 & .809 & .616 & .775 & .902 & .793 & .748 & .915 & .918 & .609 / .283 & .447 & 9.77 \\
OPSD & .857 & .811 & .637 & .775 & .893 & .799 & .756 & .911 & .926 & .474 / .458 & .527 & 1.27 \\
Med-OPD & .861 & .819 & .612 & .777 & .890 & .794 & .759 & .926 & .928 & .439 / .105 & .547 & 2.35 \\
RKL-OPD & .856 & .802 & .598 & .778 & .873 & .810 & .754 & .901 & .923 & .618 / .065 & .420 & 6.62 \\
S1 BC & .789 & .668 & .329 & .715 & .864 & .749 & .709 & .848 & .853 & .299 / .204 & .440 & 10.5 \\
Qwen3-VL-8B & .487 & .314 & .027 & .480 & .467 & .572 & .475 & .588 & .284 & .318 / $-$.003 & .540 & 3.25 \\
Qwen3-VL-32B & .773 & .633 & .349 & .695 & .821 & .705 & .642 & .834 & .876 & .000 / .000 & .520 & 2.24 \\
MedGemma-27B & .789 & .752 & .589 & .734 & .801 & .650 & .784 & .832 & .905 & .442 / .654 & .400 & 0.91 \\
MedGemma-1.5-4B & .780 & .744 & .589 & .704 & .836 & .674 & .737 & .802 & .937 & $-$.052 / .456 & .460 & 0.56 \\
Lingshu-32B & .696 & .558 & .192 & .639 & .771 & .544 & .564 & .828 & .812 & .141 / .048 & .480 & 1.85 \\
Patho-R1-7B & .681 & .474 & .116 & .629 & .685 & .595 & .577 & .711 & .796 & .000 / .000 & .480 & 3.50 \\
PathAgent & .525 & .324 & .027 & .520 & .679 & .465 & .485 & .469 & .547 & $-$.058 / .079 & .080 & 1.57 \\
PathNavigate & .560 & .372 & .089 & .543 & .624 & .444 & .572 & .510 & .646 & .059 / .286 & .360 & 1.50 \\
BEACON & .484 & .310 & .034 & .494 & .461 & .500 & .320 & .540 & .568 & $-$.037 / .056 & .000 & 1.61 \\
\bottomrule
\end{tabular}
\end{adjustbox}
\end{table*}

\subsection{Seeds and hyper-parameters}
\label{sec:supp_robust}

\paragraph{Six seeds.}
\Cref{tab:supp_seeds} adds seeds 83, 29 and 41 at 45 and 90 steps.
At 90 steps, EPD and EPD, $\varepsilon_{\text{F}}{=}0$ outperform EPD, $\varepsilon_{\text{N}}{=}\varepsilon_{\text{F}}{=}0$ on all six seeds.
Over the six seeds, EPD improves on $\varepsilon_{\text{N}}{=}\varepsilon_{\text{F}}{=}0$ by 3.1 points and on $\varepsilon_{\text{F}}{=}0$ by 2.5 points, and outperforms both on every seed (paired $t$-test over seeds, $p=0.008$ and $0.017$; sign test $p=0.016$).
On CAMELYON17, EPD seed 83 reaches 0.892.

\begin{table}[t]
\caption{\textbf{Six seeds} (CAMELYON16 test AUROC). Rows with only radii are variants of EPD.}
\label{tab:supp_seeds}
\centering\small
\setlength{\tabcolsep}{2.2pt}
\resizebox{\linewidth}{!}{\begin{adjustbox}{max width=\linewidth}
\begin{tabular}{@{}llcccccccc@{}}
\toprule
Steps & Arm & 53 & 7 & 83 & 61 & 29 & 41 & mean$\pm$s.d. & W/L vs.\ $\varepsilon_{\text{N}}{=}\varepsilon_{\text{F}}{=}0$ \\
\midrule
45 & EPD & .827 & .817 & .828 & .829 & .808 & .827 & .822$\pm$.008 & 3/3 \\
45 & $\varepsilon_{\text{F}}{=}0$ & .843 & .828 & .829 & .814 & .821 & .823 & .826$\pm$.009 & 2/4 \\
45 & $\varepsilon_{\text{N}}{=}\varepsilon_{\text{F}}{=}0$ & .844 & .797 & .837 & .822 & .819 & .825 & .824$\pm$.016 & -- \\
\midrule
90 & EPD & .910 & .883 & .877 & .871 & .865 & .864 & \textbf{.878}$\pm$.017 & 6/0 \\
90 & $\varepsilon_{\text{F}}{=}0$ & .847 & .847 & .867 & .851 & .854 & .854 & .853$\pm$.007 & 6/0 \\
90 & $\varepsilon_{\text{N}}{=}\varepsilon_{\text{F}}{=}0$ & .844 & .833 & .863 & .851 & .837 & .852 & .847$\pm$.011 & -- \\
\bottomrule
\end{tabular}
\end{adjustbox}}
\end{table}

\paragraph{Sensitivity.}
\Cref{tab:supp_sens} varies one setting of EPD at 90 steps.
Every run reaches 0.842--0.903, and each three-seed group (0.862--0.894) exceeds every trained baseline of \cref{tab:main} (at most 0.852), except ACE 0.1 (0.849), which matches removing ACE (\cref{tab:abl}).
Verifying more turns with longer branches ($n_v=6$, $h=8$) reaches 0.894 with fewer reads (45.6 vs.\ 51.9), and a learning rate of $2\times10^{-5}$ reaches 0.887 with 39.6 reads and the highest $\kappa_{\text{meas}}$ (0.739).
\Cref{fig:supp_tune}a compares every run with the published and tuned baselines; the mean over all EPD runs is 0.871, against 0.822 for the outcome-RL runs and 0.839 for the OPD runs.

\begin{table}[t]
\caption{\textbf{Sensitivity} (90 steps, base EPD, CAMELYON16 test; mean over seeds 7/53/61).}
\label{tab:supp_sens}
\centering\small
\setlength{\tabcolsep}{3pt}
\resizebox{\linewidth}{!}{\begin{adjustbox}{max width=\linewidth}
\begin{tabular}{@{}lcc|lcc@{}}
\toprule
Change & AUROC & $\kappa_{\text{meas}}$ & Change & AUROC & $\kappa_{\text{meas}}$ \\
\midrule
none (EPD) & .888 & .668 & $n_n=16$ & .862 & .664 \\
F-answer 0.6 & .863 & .608 & survey 8 & .870 & .698 \\
$\bar\varepsilon=0.5$ & .873 & .664 & lr $2\times10^{-5}$ & .887 & .739 \\
$\bar\varepsilon=1.0$ & .867 & .644 & ACE 0.1 & .849 & .659 \\
R radius 0.6 & .868 & .689 & ACE 1.0 & .867 & .669 \\
coverage return & .862 & .685 & $n_v=6$, $h=8$ & .894 & .674 \\
\bottomrule
\end{tabular}
\end{adjustbox}}
\end{table}

\subsection{Strength of the baselines}
\label{sec:supp_mil}

\paragraph{ACE on the baselines.}
ACE is part of EPD (\cref{sec:obj}); without it, AUROC falls from 0.888 to 0.849 (\cref{tab:abl}).
\Cref{tab:supp_ace} adds the same loss (weight 0.3) to the two strongest OPD baselines, with everything else unchanged.
Both degrade (from 0.847 to 0.832 and from 0.852 to 0.836), and EPD remains above both on every seed (seed 61: $+0.045$, $p=0.019$ against ViGOS + ACE; $+0.050$, $p=0.016$ against RKL-OPD + ACE).
With ACE held fixed, the two projections add 4.5 points (EPD, $\varepsilon_{\text{N}}{=}\varepsilon_{\text{F}}{=}0$: 0.843), so the gain of EPD comes from the projections; ACE keeps the answer heads that provide the returns accurate (\cref{sec:obj}).

\begin{table}[t]
\caption{\textbf{ACE on the OPD baselines} (CAMELYON16 test AUROC, 90 steps).}
\label{tab:supp_ace}
\centering\small
\setlength{\tabcolsep}{3pt}
\begin{adjustbox}{max width=\linewidth}
\begin{tabular}{@{}lccc@{}}
\toprule
Method & seeds 7 / 53 / 61 & mean & reads \\
\midrule
ViGOS & .859 / .837 / .846 & .847 & 60.4 \\
ViGOS + ACE & .832 / .838 / .825 & .832 & 60.7 \\
RKL-OPD & .844 / .854 / .859 & .852 & 60.1 \\
RKL-OPD + ACE & .852 / .835 / .821 & .836 & 59.5 \\
\midrule
EPD & .883 / .910 / .871 & .888 & 51.9 \\
\bottomrule
\end{tabular}
\end{adjustbox}
\end{table}

\begin{figure*}[t]
\centering
\includegraphics[width=\linewidth]{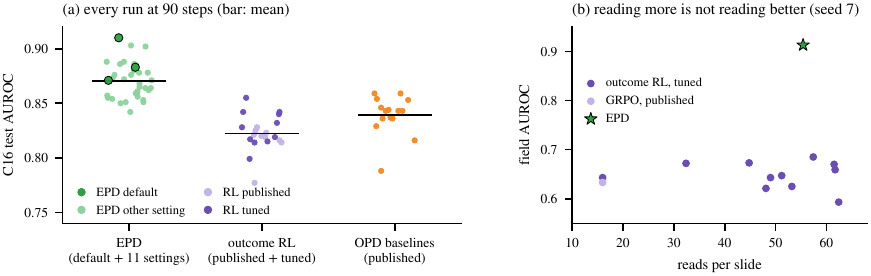}
\caption{\textbf{Settings of EPD against published and tuned baselines} (C16 test, 90 steps).
(a) Every run: EPD with its default and the 11 settings of \cref{tab:supp_sens}, the GRPO family of \cref{tab:main} and the tuned configurations of \cref{tab:supp_grpo}, and the OPD baselines of \cref{tab:main}; bars are group means.
(b) Reads per slide against field AUROC for the configurations of \cref{tab:supp_grpo}.}
\label{fig:supp_tune}
\end{figure*}

\paragraph{Tuning the outcome-RL baselines.}
\Cref{tab:supp_grpo} retrains the GRPO family for 90 steps (seed 7) without the read cost, with a minimum number of reads before STOP, a larger lesion reward, a larger group or a lower learning rate.
The best configuration, GiGPO with the lesion reward and at least 48 reads, reaches 0.855; every configuration remains below EPD with the same seed (0.883; \cref{fig:supp_tune}).
Reading more does not close the gap: the tuned policies read up to 62 fields, but the AUROC of their highest field answer remains at 0.59--0.69 against 0.913 for EPD, so the fields they read are answered poorly (\cref{fig:supp_tune}b).

\begin{table}[t]
\caption{\textbf{Tuned outcome-RL baselines} (CAMELYON16 test, 90 steps, seed 7). Field AUROC scores a slide by its highest F-answer among the read fields.}
\label{tab:supp_grpo}
\centering\footnotesize
\setlength{\tabcolsep}{3pt}
\begin{adjustbox}{max width=\linewidth}
\begin{tabular}{@{}lccc@{}}
\toprule
Configuration & AUROC & field AUROC & reads / L4 \\
\midrule
GRPO (\cref{tab:main}) & .820 & .633 & 16.0 / 0 \\
GRPO, no read cost & .842 & .685 & 57.4 / 18.0 \\
GRPO, $\ge$32 reads & .799 & .672 & 32.4 / 4.5 \\
GRPO, $\ge$64 reads & .815 & .593 & 62.4 / 20.3 \\
GRPO, group 8, no read cost & .842 & .659 & 61.7 / 36.0 \\
GRPO, lr $5{\times}10^{-6}$, no read cost & .832 & .670 & 61.5 / 34.2 \\
GRPO + lesion, $\ge$48 reads & .819 & .673 & 44.8 / 0.2 \\
GRPO + lesion $\times$2, no read cost & .817 & .625 & 53.2 / 0.0 \\
GRPO + lesion $\times$4, $\ge$48 reads & .840 & .647 & 51.2 / 29.6 \\
GiGPO, no read cost & .828 & .643 & 16.0 / 0 \\
GiGPO, $\ge$48 reads & .814 & .621 & 48.1 / 25.5 \\
GiGPO + lesion, $\ge$48 reads & .855 & .643 & 49.0 / 13.5 \\
\midrule
EPD & .883 & .913 & 55.4 / 18.9 \\
\bottomrule
\end{tabular}
\end{adjustbox}
\end{table}

\paragraph{Whole-slide MIL at restricted tile budgets.}
Whole-slide MIL classifiers (\cref{sec:supp_base}) are trained on every tissue tile and output only a slide score.
In \cref{tab:supp_mil}, they receive $k$ random tissue tiles per slide at test time.
With 16 or 64 tiles they reach 0.66--0.80; even with 256 tiles, about five times EPD's 52 reads, they reach 0.827--0.891, at most 0.003 above EPD.
A budgeted coarse-to-fine MIL reader in the style of PathCTM~\cite{pathctm} chooses which fields to open, like the agent (gated ABMIL on CONCH features at three scales, each scale choosing by attention which fields to open at the next; seeds 7/53/61).
With the agent's budget of 64 fields it reaches 0.776$\pm$0.036 on CAMELYON16 test, 11 points below EPD, and 0.751 / 0.823 with 32 / 128 fields; on CAMELYON17 it reaches 0.894 (EPD 0.899).
EPD reads 52 fields on average and, unlike either MIL reader, also returns the stage, the measured diameter and the evidence fields behind its decision.

\begin{table}[t]
\caption{\textbf{MIL with restricted input} (CAMELYON16 test AUROC). Top: whole-slide MIL given $k$ random tissue tiles (mean over MIL seeds 7/17/29; CONCH tiles 224\,$\mu$m, Midnight tiles 112\,$\mu$m). Bottom: a budgeted coarse-to-fine MIL reader and EPD at test budgets $B=32/64/128$ (seeds 7/53/61).}
\label{tab:supp_mil}
\centering\small
\setlength{\tabcolsep}{3pt}
\begin{adjustbox}{max width=\linewidth}
\begin{tabular}{@{}lccc@{}}
\toprule
& \multicolumn{3}{c}{random tissue tiles per slide} \\
\cmidrule(l){2-4}
MIL & 16 & 64 & 256 \\
\midrule
CONCH + ABMIL & .701 & .800 & .879 \\
CONCH + TransMIL & .683 & .788 & .891 \\
Midnight + ABMIL & .685 & .742 & .827 \\
Midnight + TransMIL & .661 & .738 & .842 \\
\midrule
& \multicolumn{3}{c}{fields at the finest scale} \\
\cmidrule(l){2-4}
& 32 & 64 & 128 \\
\midrule
PathCTM-style reader & .751 & .776 & .823 \\
EPD & .890 & .888 & .889 \\
\bottomrule
\end{tabular}
\end{adjustbox}
\end{table}

\subsection{Mechanism}
\label{sec:supp_mechres}

\begin{figure}[t]
\centering
\includegraphics[width=\linewidth]{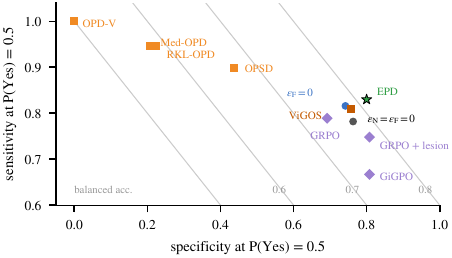}
\caption{\textbf{Report operating point.} Sensitivity and specificity of the slide report at $P(\text{Yes})=0.5$ on C16 test (mean over seeds 7/53/61); gray lines: balanced accuracy.}
\label{fig:supp_gap}
\end{figure}

\paragraph{Detectability and report operating point.}
\Cref{fig:mech}a scores every field read by the 12 trained arms on CAMELYON16 test against the annotated tumor area in the field: the AUROC of the field answer, tumor against tumor-free fields, median over arms; a cell is shown if at least 5 arms have 10 tumor fields in it.
At L1 and L2, fields with less than 10\% tumor are at chance (0.42--0.59); only at L3 and L4 with at least 1\% tumor do the answers separate (0.78--0.95).
More than half of the L1 reads that touch a tumor contain less than 1\% tumor, so a teacher that points at such a field at low power gives the student a target it cannot detect (G2 in \cref{tab:layers}), which is the case that CAP models.
\Cref{fig:supp_gap} shows where each arm's report decides at $P(\text{Yes})=0.5$.
OPD-V classifies all 80 negative test slides as positive, Med-OPD and RKL-OPD 79\% and 78\% of them, and OPSD 56\%, a confidence-without-information failure that the report projection addresses (\cref{sec:views}); EPD has the highest accuracy at this threshold (0.811).

\begin{figure*}[t]
\centering
\includegraphics[width=\linewidth]{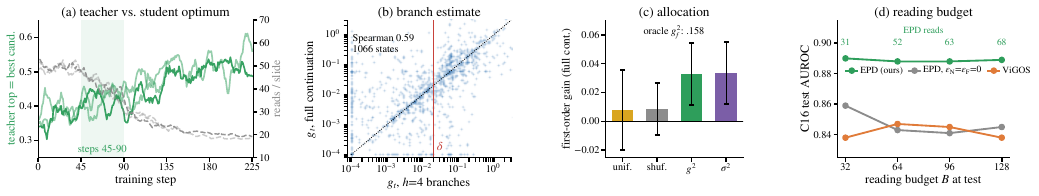}
\caption{\textbf{Teacher agreement, branch estimate, allocation and test budget.}
(a) Fraction of verified N-turns where the teacher's top action is the best candidate (solid, EPD seeds 7/53/61) and reads per slide (dashed).
(b) $g_t$ from $h=4$ branches vs.\ full continuations (1066 development states).
(c) Trajectory gain of four allocations, measured with full continuations (mean$\pm$s.e.).
(d) C16 test AUROC vs.\ test budget $B$; numbers are EPD's reads.}
\label{fig:supp_mech}
\end{figure*}

\paragraph{Branch estimate and allocation.}
\Cref{tab:supp_h2} gives the full-continuation measurement behind \cref{fig:supp_mech}b,c (48 development slides, seeds 7/53/61, three trajectories per slide).
The top quarters of the branch and full-continuation spans overlap by 0.625, 2.5 times chance.
In the training logs the teacher's top action is the best verified candidate on 0.37--0.40 of verified states at 45 steps, 0.41--0.44 at 90 steps and about 0.50 at 180 steps, and the mean span $g_t$ falls from 0.120 to 0.074 between 45 and 180 steps as reads fall from 49 to 21.
The threshold $\delta$ skips 54\% of states; 77\% of skipped states have a full-continuation span below $\delta$, against 19\% of kept states, so the threshold mainly removes turns without a genuine difference between candidates.
An oracle allocation that knows the full-continuation spans reaches a first-order gain of $+0.158$; since $g^2$ and $\sigma^2$ allocation give the same gain ($+0.033$), replacing $\sigma_t$ by its Popoviciu bound costs nothing.
The same measurement on the states of two OPD baselines, each with the privileged teacher it is trained with (seed 61, 356 states each), shows that the gap also arises for other teachers: the teacher's top action is the best candidate on 0.326 of OPD-V states (lesion hint; random candidate 0.371), falling from 0.529 at L0 to 0.308 at L3, and on 0.385 of ViGOS states (label hint; random 0.383; \cref{fig:mech}b).
On the states of EPD and both ablations, the loss of following the teacher's top action (best full-continuation return minus that of the top action, averaged per slide) concentrates on the slides whose development report is wrong: it is 0.25--0.27 there against 0.012--0.019 on correctly reported slides, and separates the two with AUROC 0.86--0.91 (one-sided Mann--Whitney $p<10^{-4}$).

\begin{table}[t]
\caption{\textbf{Branch estimate and allocation} with full greedy continuations on the development slides (first-order trajectory gain in nats of report return, verified turns).}
\label{tab:supp_h2}
\centering\small
\setlength{\tabcolsep}{3pt}
\resizebox{0.8\linewidth}{!}{\begin{adjustbox}{max width=\linewidth}
\begin{tabular}{@{}lc@{}}
\toprule
& EPD \\
\midrule
states (verified) & 1066 (540) \\
Spearman($g_t$ branch, full) & .593 \\
top-quarter overlap (chance .25) & .625 \\
argmax agreement (random) & .548 (.441) \\
skipped by $\delta$ & .536 \\
full span $<\delta$: skipped / kept & .769 / .188 \\
\midrule
gain, $g^2$ allocation & +.033 \\
gain, uniform & +.008 \\
gain, shuffled $g^2$ & +.009 \\
gain, $\sigma^2$ allocation & +.033 \\
gain, oracle $g^2$ & +.158 \\
\bottomrule
\end{tabular}
\end{adjustbox}}
\end{table}

\paragraph{Test budget.}
\Cref{fig:supp_mech}d evaluates the 90-step checkpoints, trained with $B=64$, at other test budgets.
EPD reaches 0.890 / 0.888 / 0.888 / 0.889 at $B=32/64/96/128$ with 30.9 / 51.9 / 63.0 / 68.2 reads; with 31 reads at $B=32$ it is already above every baseline at $B=64$.
ViGOS and Med-OPD read more when allowed (109.6 and 111.1 fields at $B=128$) without improving their AUROC (0.838 and 0.821), and EPD with $\varepsilon_{\text{N}}{=}\varepsilon_{\text{F}}{=}0$ peaks at $B=32$ (0.859).

\paragraph{Navigation without scores.}
\Cref{tab:supp_nav} measures navigation only from where each agent reads: a read is a hit if its field intersects an annotated lesion (49 positive test slides, 1591 lesions), and the 16 survey fields, which all arms share, are excluded.
EPD hits a lesion after the survey on 0.667 of the positive slides, against 0.347--0.476 for its three ablations ($p<0.001$, paired bootstrap over slides, 10000 resamples), the same ordering as the AUROC ablation of \cref{tab:abl}.
EPD matches the hit rate of the strongest OPD baselines (Med-OPD 0.673, OPSD 0.626) with about half their post-survey reads (19 vs.\ 40--42), at the highest 40$\times$ precision of all arms (0.231, tied with OPSD).

\begin{table*}[t]
\caption{\textbf{Navigation without scores} on the 49 positive CAMELYON16 test slides (90 steps, mean$\pm$s.d. over seeds 7/53/61).
Precision: fraction of post-survey reads on a lesion.
Last column: paired bootstrap difference in the slide hit rate (one-sided $p$).
The GRPO arms read nothing after the survey.}
\label{tab:supp_nav}
\centering\small
\setlength{\tabcolsep}{3pt}
\begin{adjustbox}{max width=\linewidth}
\begin{tabular}{@{}l cc c cc ccc c@{}}
\toprule
& \multicolumn{2}{c}{post-survey reads} & slides with & \multicolumn{2}{c}{precision} & \multicolumn{3}{c}{lesions hit after survey} & EPD $-$ arm \\
\cmidrule(lr){2-3}\cmidrule(lr){5-6}\cmidrule(lr){7-9}
Method & 10$\times$ & 40$\times$ & post-survey hit & 10$\times$ & 40$\times$ & ITC & micro & macro & ($p$) \\
\midrule
EPD & 7.2 & 11.4 & \textbf{.667}{\scriptsize$\pm$.042} & .166 & .231 & .152 & .251 & .568 & -- \\
EPD, $\varepsilon_{\text{F}}{=}0$ & 6.9 & 7.0 & .476{\scriptsize$\pm$.108} & .120 & .136 & .086 & .118 & .351 & +.190 ($<$.001) \\
EPD, $\varepsilon_{\text{N}}{=}0$ & 3.6 & 4.0 & .415{\scriptsize$\pm$.069} & .083 & .221 & .086 & .119 & .198 & +.252 ($<$.001) \\
EPD, $\varepsilon_{\text{N}}{=}\varepsilon_{\text{F}}{=}0$ & 3.9 & 5.2 & .347{\scriptsize$\pm$.060} & .063 & .166 & .071 & .091 & .189 & +.320 ($<$.001) \\
\midrule
ViGOS & 13.8 & 26.0 & .571{\scriptsize$\pm$.017} & .163 & .161 & .128 & .166 & .405 & +.095 (.089) \\
OPD-V & 7.0 & 33.5 & .415{\scriptsize$\pm$.010} & .170 & .148 & .064 & .084 & .315 & +.252 ($<$.001) \\
OPSD & 5.8 & 34.7 & .626{\scriptsize$\pm$.042} & .183 & .231 & .141 & .180 & .568 & +.041 (.25) \\
Med-OPD & 8.0 & 34.1 & .673{\scriptsize$\pm$.029} & .202 & .204 & .140 & .191 & .423 & $-$.007 (.56) \\
RKL-OPD & 7.0 & 32.6 & .408{\scriptsize$\pm$.029} & .160 & .150 & .059 & .070 & .315 & +.259 ($<$.001) \\
\bottomrule
\end{tabular}
\end{adjustbox}
\end{table*}

\subsection{Training length}
\label{sec:supp_lenres}

\paragraph{Training length.}
\Cref{tab:supp_len} gives, for every arm and length, the length rule of \cref{sec:length} and what longer training costs.
Our three arms read 7.9--12.4 sub-fields per development slide at 90 steps and at most 0.3 from 135 steps on, so the rule selects 90 steps; their lesion visits then fall to those of the survey alone (\cref{tab:supp_lenloc}).
The baselines degrade as well: from 90 to 225 steps the five OPD baselines visit fewer isolated-tumor-cell lesions (0.620--0.660 to 0.590--0.625) and become overconfident (ECE 0.13--0.47 to 0.26--0.61), and OPD-V and RKL-OPD also lose AUROC (0.842 to 0.774, 0.852 to 0.610); the GRPO arms never read beyond the survey, and their ITC recall falls (0.295 to 0.250, 0.319 to 0.279; \cref{tab:len}).
No arm gains uniformly from longer training, and the length is set by the reading rule, not by the AUROC of any arm.

\begin{table*}[t]
\caption{\textbf{What longer training costs} (S2 steps; C16 test unless marked dev; mean over seeds 7/53/61).
dev 40$\times$: 40$\times$ sub-fields read per development slide, the length rule (longest length at which every navigating arm reads at least one, here 90 steps); visited ITC: fraction of isolated-tumor-cell lesions inside a read field (survey alone: .562); ECE: 10 bins on $\sigma(r_D)$.
\dn{Red}: dev 40$\times$ below 1 (rule fails), or worse than the arm's own value at 90 steps. Our arms stop reading at 40$\times$ and fall back to the survey's lesions; the OPD baselines visit fewer lesions and become overconfident, and two of them lose AUROC.}
\label{tab:supp_len}
\centering\small
\setlength{\tabcolsep}{2.2pt}
\resizebox{\linewidth}{!}{\begin{adjustbox}{max width=\linewidth}
\begin{tabular}{@{}l ccccc c cccc c cccc c ccccc@{}}
\toprule
& \multicolumn{5}{c}{dev 40$\times$ reads / slide (rule)} && \multicolumn{4}{c}{visited ITC} && \multicolumn{4}{c}{ECE$\downarrow$} && \multicolumn{5}{c}{AUROC} \\
\cmidrule(lr){2-6}\cmidrule(lr){8-11}\cmidrule(lr){13-16}\cmidrule(l){18-22}
Method & 45 & 90 & 135 & 180 & 225 && 90 & 135 & 180 & 225 && 90 & 135 & 180 & 225 && 45 & 90 & 135 & 180 & 225 \\
\midrule
OPD-V & 27.0 & 30.5 & 28.9 & 26.6 & 22.8 && .625 & \dn{.613} & \dn{.615} & \dn{.617} && .473 & \dn{.556} & \dn{.592} & \dn{.609} && .841 & .842 & \dn{.812} & \dn{.781} & \dn{.774} \\
ViGOS & 21.3 & 23.3 & 24.9 & 26.3 & 27.2 && .660 & .668 & \dn{.643} & \dn{.625} && .134 & \dn{.167} & \dn{.202} & \dn{.255} && .826 & .847 & .852 & .854 & .860 \\
OPSD & 30.0 & 32.0 & 34.1 & 36.5 & 37.6 && .625 & \dn{.602} & \dn{.591} & \dn{.590} && .240 & \dn{.378} & \dn{.486} & \dn{.560} && .797 & .838 & .854 & .877 & .871 \\
Med-OPD & 26.9 & 30.7 & 31.3 & 30.7 & 28.1 && .650 & \dn{.644} & \dn{.632} & \dn{.620} && .274 & \dn{.437} & \dn{.530} & \dn{.576} && .783 & .816 & .830 & .852 & .845 \\
RKL-OPD & 27.2 & 29.6 & 28.7 & 24.8 & 19.4 && .620 & \dn{.610} & \dn{.603} & \dn{.602} && .379 & \dn{.510} & \dn{.568} & \dn{.604} && .818 & .852 & \dn{.798} & \dn{.756} & \dn{.610} \\
\midrule
GRPO & 0.0 & 0.0 & 0.0 & 0.0 & 0.0 && .562 & .562 & .562 & .562 && .209 & .184 & .185 & .205 && .781 & .817 & .825 & .826 & .821 \\
GRPO + lesion & 0.0 & 0.0 & 0.0 & 0.0 & 0.0 && .562 & .562 & .562 & .562 && .178 & \dn{.188} & \dn{.200} & \dn{.197} && .783 & .822 & .829 & \dn{.821} & \dn{.820} \\
\midrule
EPD, $\varepsilon_{\text{N}}{=}\varepsilon_{\text{F}}{=}0$ & 24.4 & 7.9 & \dn{0.1} & \dn{0.0} & \dn{0.0} && .592 & \dn{.564} & \dn{.564} & \dn{.564} && .157 & .107 & .126 & .154 && .821 & .843 & .882 & .899 & .895 \\
EPD, $\varepsilon_{\text{F}}{=}0$ & 23.9 & 9.0 & \dn{0.3} & \dn{0.0} & \dn{0.0} && .621 & \dn{.564} & \dn{.564} & \dn{.564} && .172 & .131 & .096 & .149 && .828 & .848 & .879 & .899 & .903 \\
EPD & 22.9 & 12.4 & \dn{0.3} & \dn{0.0} & \dn{0.0} && .645 & \dn{.564} & \dn{.564} & \dn{.564} && .117 & .108 & .097 & \dn{.133} && .824 & .888 & \dn{.882} & .894 & .895 \\
\bottomrule
\end{tabular}
\end{adjustbox}}
\end{table*}

\begin{figure}[t]
\centering
\includegraphics[width=\linewidth]{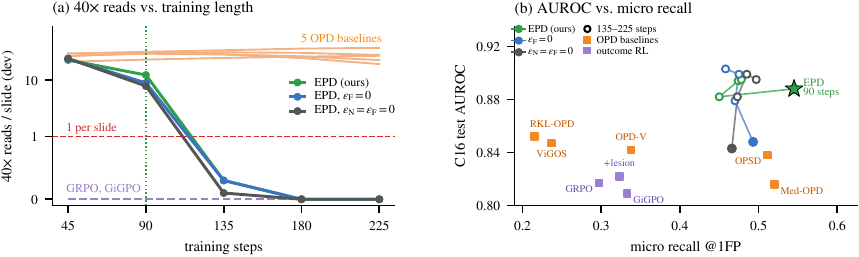}
\caption{\textbf{Reading at 40$\times$ and micro-metastasis recall against training length.} (a) 40$\times$ (L4) sub-fields read per development slide against S2 training steps (mean over seeds 7/53/61); red dashed: the one-per-slide threshold of the length rule; dotted: the training length (90 steps). (b) C16 test AUROC against micro-metastasis recall at one false-positive field per slide, as in \cref{fig:mech}c.}
\label{fig:supp_l4}
\end{figure}

\paragraph{Ablations at 45 steps.}
At 45 steps all agents still read about 58 fields, and the ablations of \cref{tab:abl} lie within 0.82--0.84 (\cref{tab:supp_abl45}).

\begin{table*}[t]
\caption{\textbf{Ablations and baselines at 45 steps} (CAMELYON16 test; mean over seeds 7/53/61).}
\label{tab:supp_abl45}
\centering\small
\setlength{\tabcolsep}{4pt}
\begin{adjustbox}{max width=\linewidth}
\begin{tabular}{@{}lccc|lc@{}}
\toprule
Ablation & AUROC & $\kappa_{\text{meas}}$ & reads / L4 & Baseline & AUROC \\
\midrule
EPD (full) & .824 & .628 & 57.9 / 21.5 & $\varepsilon_{\text{F}}{=}0$ & .828 \\
$\varepsilon_{\text{N}}=0$ & .827 & .653 & 58.3 / 22.3 & $\varepsilon_{\text{N}}{=}\varepsilon_{\text{F}}{=}0$ & .821 \\
$\varepsilon_{\text{R}}=0$ & .833 & .642 & 58.1 / 21.6 & GRPO & .781 \\
teacher F-view $=$ evidence & .826 & .559 & 57.7 / 20.8 & GRPO + lesion & .783 \\
uniform $\varepsilon_t$ & .835 & .605 & 58.2 / 22.6 & OPD-V & .841 \\
$\bar\varepsilon=0.1$ & .832 & .640 & 58.0 / 21.6 & ViGOS & .826 \\
largest-lesion hint & .825 & .650 & 59.3 / 27.0 & OPSD & .797 \\
 &  &  &  & Med-OPD & .783 \\
 &  &  &  & RKL-OPD & .818 \\
\bottomrule
\end{tabular}
\end{adjustbox}
\end{table*}

\begin{figure*}[t]
\centering
\includegraphics[width=0.80\linewidth]{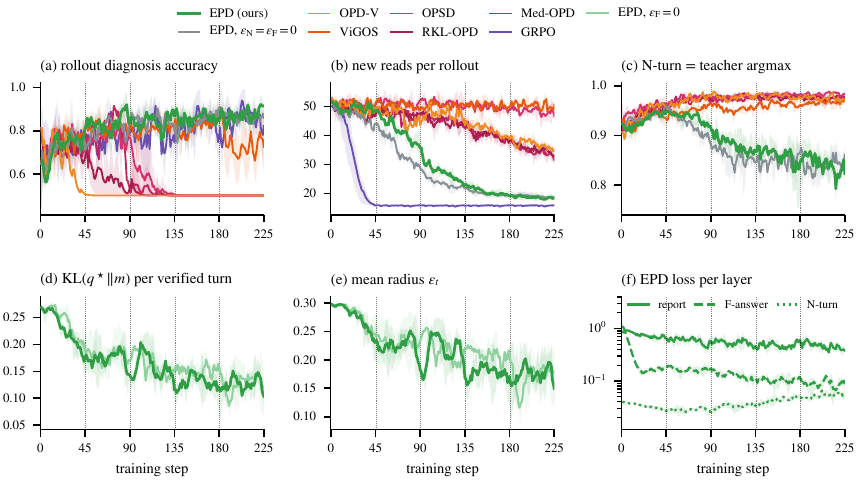}
\caption{\textbf{Training dynamics} over 225 S2 steps (seeds 7/53/61; line: mean, band: min--max; dotted lines: 45-step segments).
(a) Diagnosis accuracy of the training rollouts; (b) new reads per rollout; (c) fraction of N-turns whose action is the teacher's argmax; (d) $\mathrm{KL}(q^\star_t\|m_t)$ per verified turn and (e) mean radius $\varepsilon_t$ of EPD and EPD, $\varepsilon_{\text{F}}{=}0$; (f) loss of EPD on each layer.}
\label{fig:supp_train}
\end{figure*}

\paragraph{Training dynamics.}
\Cref{fig:supp_train} follows the training rollouts over 225 steps.
In OPD-V, OPSD, RKL-OPD and Med-OPD the student's N-turn action equals the teacher's argmax on 0.97--0.98 of turns at the end of training, and their rollout diagnosis accuracy falls to 0.50: on the balanced training batches the report gives the same answer on every slide.
EPD follows the teacher's argmax on 0.82 of N-turns at 225 steps, and its rollout accuracy rises from 0.62 to 0.91 while its new reads fall from 49 to 19 per rollout.
From 90 to 135 steps the reads of our three arms fall from 29--36 to 22--24 per rollout while their rollout accuracy remains unchanged (EPD 0.88 at both lengths); the length rule of \cref{sec:length} stops training before these steps.
EPD's KL to the teacher per verified turn falls from 0.26 to 0.13, and its field-answer and report losses fall from 0.55 to 0.09 and from 0.89 to 0.41.

\setlength{\dblfloatsep}{8pt plus 2pt minus 2pt}

\paragraph{Localization against training length.}
\Cref{tab:supp_lenloc} repeats the lesion recall of \cref{tab:main} at every length of our arms, with the length rule and a survey-only reference (C16 test, same code and definitions).
Once our arms stop reading at 40$\times$ (135 steps on), their visits to isolated tumor cells and micro-metastases fall to those of the survey alone (0.562 / 0.570) and the diameter error grows by 0.2--0.3\,mm.
EPD's recall at one false-positive 10$\times$ field also drops (ITC 0.525 to 0.468--0.482, micro 0.545 to 0.450--0.478).
Trained for 135--225 steps, the OPD baselines reach at most 0.474 ITC and 0.523 micro recall (Med-OPD), below EPD at 90 steps.
Slide-level AUROC therefore does not reveal what longer training loses; the length rule of \cref{sec:length} keeps the longest length at which small lesions are still read.

\begin{table*}[t]
\caption{\textbf{Training length and navigation} (C16 test, mean over seeds 7/53/61). dev 40$\times$: 40$\times$ sub-fields per development slide, the length rule (\checkmark: ${\ge}1$; shaded rows fail it); \dn{red}: worse than the arm's own value at 90 steps. Reads include the 16 survey fields; visited: fraction of lesions inside a read field; recall at one false-positive field per slide (1291 isolated-tumor-cell lesions on 44 slides, 263 micro-metastases on 45 slides); p: slide-cluster paired bootstrap of micro-metastasis recall, EPD at 90 steps against the row; MAE of the measured largest diameter in mm. From 135 steps on every arm reads only the survey fields, visits the same lesions as the survey-only policy (last row) and recalls fewer small lesions; slide AUROC does not reveal this loss.}
\label{tab:supp_lenloc}
\centering\footnotesize
\setlength{\tabcolsep}{2.5pt}
\begin{adjustbox}{max width=\linewidth}
\begin{tabular}{@{}l c c cc cc ccc c c c@{}}
\toprule
& & & \multicolumn{2}{c}{reads / slide} & \multicolumn{2}{c}{visited} & \multicolumn{3}{c}{recall @1FP} & & & \\
\cmidrule(lr){4-5}\cmidrule(lr){6-7}\cmidrule(lr){8-10}
Method & steps & dev 40$\times$ & all & 40$\times$ & ITC & micro & ITC & micro & macro & $p$ (micro) & MAE$\downarrow$ & AUROC \\
\midrule
EPD & 90 & 12.4\,\checkmark & 34.5 & 11.7 & .645 & .669 & .525 & .545 & .892 & -- & 2.09 & .888 \\
\rowcolor{gray!10} & 135 & \dn{0.3} & 17.3 & \dn{0.3} & \dn{.564} & \dn{.570} & \dn{.476} & \dn{.450} & \dn{.865} & ${<}.001$ & \dn{2.31} & \dn{.882} \\
\rowcolor{gray!10} & 180 & \dn{0.0} & 16.1 & \dn{0.0} & \dn{.564} & \dn{.570} & \dn{.482} & \dn{.474} & \dn{.874} & .002 & \dn{2.33} & .894 \\
\rowcolor{gray!10} & 225 & \dn{0.0} & 16.0 & \dn{0.0} & \dn{.564} & \dn{.570} & \dn{.468} & \dn{.478} & \dn{.865} & .007 & \dn{2.42} & .895 \\
EPD, $\varepsilon_{\text{F}}{=}0$ & 90 & 9.0\,\checkmark & 31.7 & 8.8 & .621 & .629 & .477 & .493 & .874 & .002 & 2.09 & .848 \\
\rowcolor{gray!10} & 135 & \dn{0.3} & 17.1 & \dn{0.4} & \dn{.564} & \dn{.570} & .477 & \dn{.470} & \dn{.865} & ${<}.001$ & \dn{2.27} & .879 \\
\rowcolor{gray!10} & 180 & \dn{0.0} & 16.1 & \dn{0.0} & \dn{.564} & \dn{.570} & .479 & \dn{.475} & \dn{.865} & .002 & \dn{2.46} & .899 \\
\rowcolor{gray!10} & 225 & \dn{0.0} & 16.0 & \dn{0.0} & \dn{.564} & \dn{.570} & \dn{.469} & \dn{.458} & \dn{.865} & ${<}.001$ & \dn{2.48} & .903 \\
EPD, $\varepsilon_{\text{N}}{=}\varepsilon_{\text{F}}{=}0$ & 90 & 7.9\,\checkmark & 29.3 & 7.9 & .592 & .589 & .462 & .466 & .856 & ${<}.001$ & 2.25 & .843 \\
\rowcolor{gray!10} & 135 & \dn{0.1} & 16.8 & \dn{0.2} & \dn{.564} & \dn{.570} & .477 & .473 & .865 & .001 & \dn{2.36} & .882 \\
\rowcolor{gray!10} & 180 & \dn{0.0} & 16.1 & \dn{0.0} & \dn{.564} & \dn{.570} & .480 & .485 & .874 & .009 & \dn{2.45} & .899 \\
\rowcolor{gray!10} & 225 & \dn{0.0} & 16.1 & \dn{0.0} & \dn{.564} & \dn{.570} & .482 & .497 & .883 & .043 & \dn{2.37} & .895 \\
\midrule
survey only (GRPO) & 90 & 0.0 & 16.0 & 0.0 & .562 & .570 & .295 & .297 & .730 & & 2.53 & .817 \\
\bottomrule
\end{tabular}
\end{adjustbox}
\end{table*}

\section{Qualitative reports and case studies}
\label{sec:supp_cases}

\begin{figure*}[t]
\centering
\includegraphics[width=\linewidth]{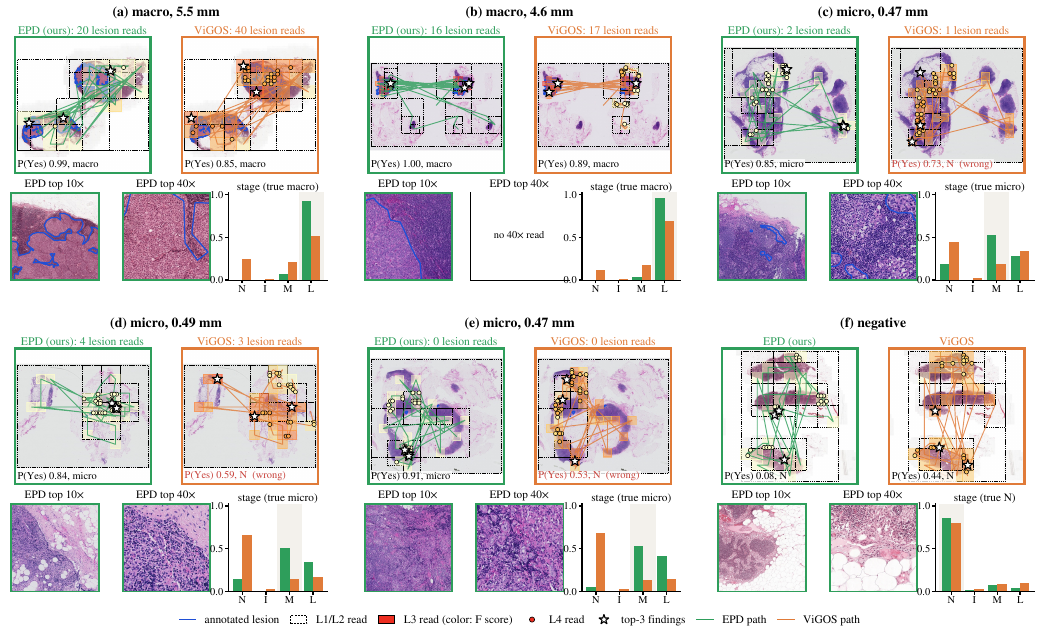}
\caption{\textbf{Further case studies}, EPD (green) and ViGOS (orange), drawn as in \cref{fig:cases} (90 steps, seed 7): (a) macro-metastasis, 5.5\,mm, (b) macro-metastasis, 4.6\,mm, (c)--(e) micro-metastases of 0.47--0.49\,mm, (f) negative slide.}
\label{fig:supp_cases}
\end{figure*}

\begin{figure*}[t]
\centering
\includegraphics[width=\linewidth]{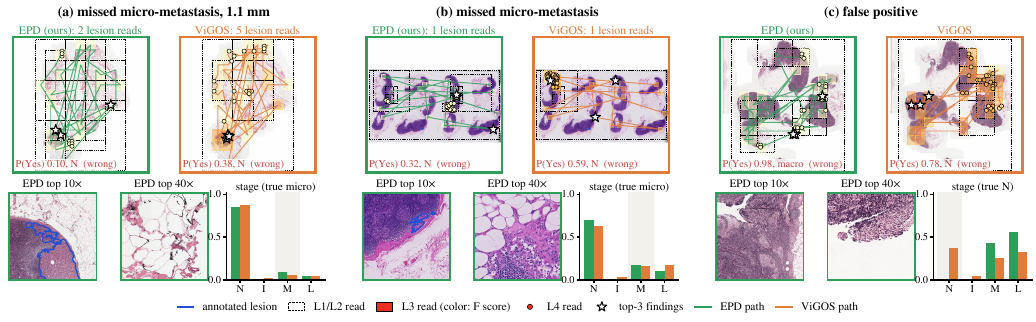}
\caption{\textbf{Failures}, EPD (green) and ViGOS (orange), drawn as in \cref{fig:cases} (90 steps, seed 7): (a) a missed 1.1\,mm micro-metastasis, (b) a missed micro-metastasis, (c) a false positive on a negative slide.}
\label{fig:supp_fail}
\end{figure*}

\paragraph{Case studies.}
\Cref{fig:supp_cases} shows six more slides on which EPD reports the correct stage and \cref{fig:supp_fail} three failures, each read by EPD (green) and ViGOS (orange) as in \cref{fig:cases}.
In \cref{fig:teaser} (90 steps), privileged OPD sees the 0.30\,mm micro-metastasis only inside an L1 region (0.04\% of the view) and scores it $-3.3$; EPD reads it at 40$\times$ (16\% lesion) and scores it $+3.1$.
In \cref{fig:cases}, ViGOS spends the whole budget on the macro-metastasis (a), which EPD finds with 43 reads; EPD reports the 0.3\,mm micro-metastasis (b) at $P(\text{Yes})=0.91$ and hits it three times among its 30 sub-fields at 40$\times$; on the negative slide (c) EPD stops after 28 reads at $P(\text{Yes})=0.08$, while ViGOS reads 49 and ends at 0.41.
The successes are selected to cover large, small and negative cases; the failures illustrate the two remaining error types.
On the two missed micro-metastases EPD reads tissue next to the lesion but its F-turns remain below the threshold at the magnification it uses, the G2 source of \cref{tab:layers}.
On the false positive, benign fields receive F-scores as high as tumor fields and the report follows them.

\begin{figure*}[t]
\centering
\includegraphics[width=0.95\linewidth,height=0.658\textheight,keepaspectratio]{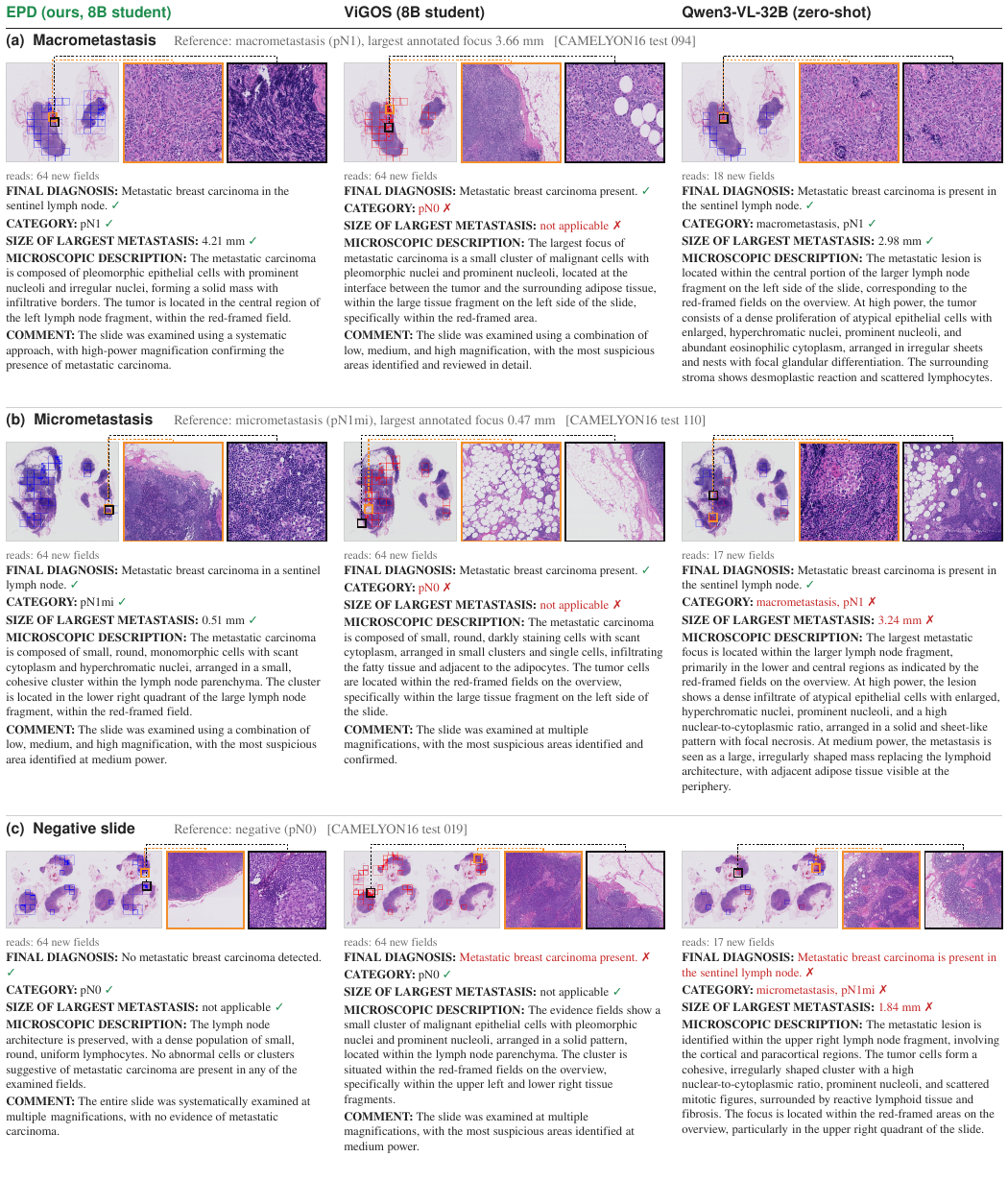}
\caption{\textbf{End-to-end reports} (CAMELYON16 test). Columns: EPD, ViGOS and the zero-shot Qwen3-VL-32B, each with its own overview and evidence map, its two top evidence fields and the report its model wrote (greedy, same prompt). Each evidence field is outlined on the overview in the colour of its thumbnail frame (orange: field 1, black: field 2; outlines enlarged to be visible) and joined to it by a dashed line. Report texts are verbatim and complete, except that the comment field of the 32B (one sentence on how the slide was examined) is omitted for space. Green check / red cross: diagnosis, pN category and size (inside the reference stage range) checked against the reference; wrong values in red. (a) ViGOS reports a metastasis with category pN0 and no size. (b) ViGOS's evidence fields miss the 0.47\,mm focus and it reports pN0; the 32B reports a 3.24\,mm macrometastasis. (c) Both baselines report a metastasis on a negative slide.}
\label{fig:qual}
\end{figure*}
\paragraph{Free-text reports.}
\Cref{fig:qual} compares reports end to end: each method writes a report with its own model from its own test episode (seed 7, 90 steps; the zero-shot Qwen3-VL-32B from its own zero-shot run), so the input differs between methods.
The input is the overview with the method's evidence map, its two top-scoring fields read at 10$\times$ or 40$\times$, and its structured result (diagnosis, stage, measured diameter, reads).
All methods get the same prompt, which asks for a pathology report in five fields (final diagnosis, pN category, size, microscopic description, comment), requires the diagnosis, category and size to match the structured result and the description to agree with them, and asks for the location of the red-framed fields; decoding is greedy.
Slides were chosen by a fixed rule: for each class, among test slides where EPD's diagnosis and stage are correct and its measured diameter lies in the reference stage range, the slide with the most baselines wrong in diagnosis, category or size (ties: lowest test index).
On the negative class, the rule picks one of five such slides; the zero-shot 32B calls 77 of the 80 test negatives positive and ViGOS 19.
The marks check only the diagnosis, category and size against the reference; the descriptions are not graded.

\end{document}